\documentclass[10pt,twocolumn,letterpaper]{article}

\usepackage[pagenumbers]{cvpr}

\usepackage{colortbl}
\usepackage{multirow}
\definecolor{bestresult}{RGB}{231,239,218}
\definecolor{secondresult}{HTML}{D4DCE8}
\newcommand{\bestscore}[1]{\cellcolor{bestresult}\textbf{#1}}
\newcommand{\secondscore}[1]{\cellcolor{secondresult}#1}
\newcommand{\methodname}{ALBUM\xspace}
\newcommand{\tabref}[1]{Table~\ref{#1}}

\definecolor{cvprblue}{rgb}{0.21,0.49,0.74}
\usepackage[breaklinks,colorlinks,allcolors=cvprblue]{hyperref}

\def\confName{CVPR}
\def\confYear{2027}

\title{\methodname: Asset Localization By Unified Matching}

\definecolor{projectlink}{cmyk}{0,1,0,0}
\author{%
  \large
  Huachen Gao\textsuperscript{1}\quad
  Xin Zhang\textsuperscript{2}\quad
  Youjia Zhang\textsuperscript{3}\quad
  Sibo Wu\textsuperscript{1}\\
  Wending Zhou\textsuperscript{4}\quad
  Bingbing Liu\textsuperscript{4}\quad
  Anpei Chen\textsuperscript{1}\quad\\[8pt]
  \textsuperscript{1}Westlake University\quad
  \textsuperscript{2}Zhejiang University\quad
  \textsuperscript{3}HUST\quad
  \textsuperscript{4}Huawei Noah's Ark Lab\quad\\[4pt]
  \href{https://gaohchen.github.io/ALBUM/}{\textcolor{projectlink}{\texttt{https://gaohchen.github.io/ALBUM}}}
}

\makeatletter
\patchcmd{\@maketitle}{\vskip .375in}{\vskip 0pt}{}{}
\patchcmd{\@maketitle}{\vspace*{24pt}}{\vspace*{8pt}}{}{}
\patchcmd{\abstract}{\vspace*{12pt}}{\vspace{8pt}\setlength{\parskip}{0pt}}{}{}
\patchcmd{\endabstract}{\vspace*{12pt}}{\vspace*{0pt}}{}{}
\makeatother

\begin{document}
\makeatletter
\g@addto@macro\@maketitle{%
  \vspace{-13.5pt}%
  \begin{minipage}{\textwidth}
    \centering
    \includegraphics[width=\linewidth]{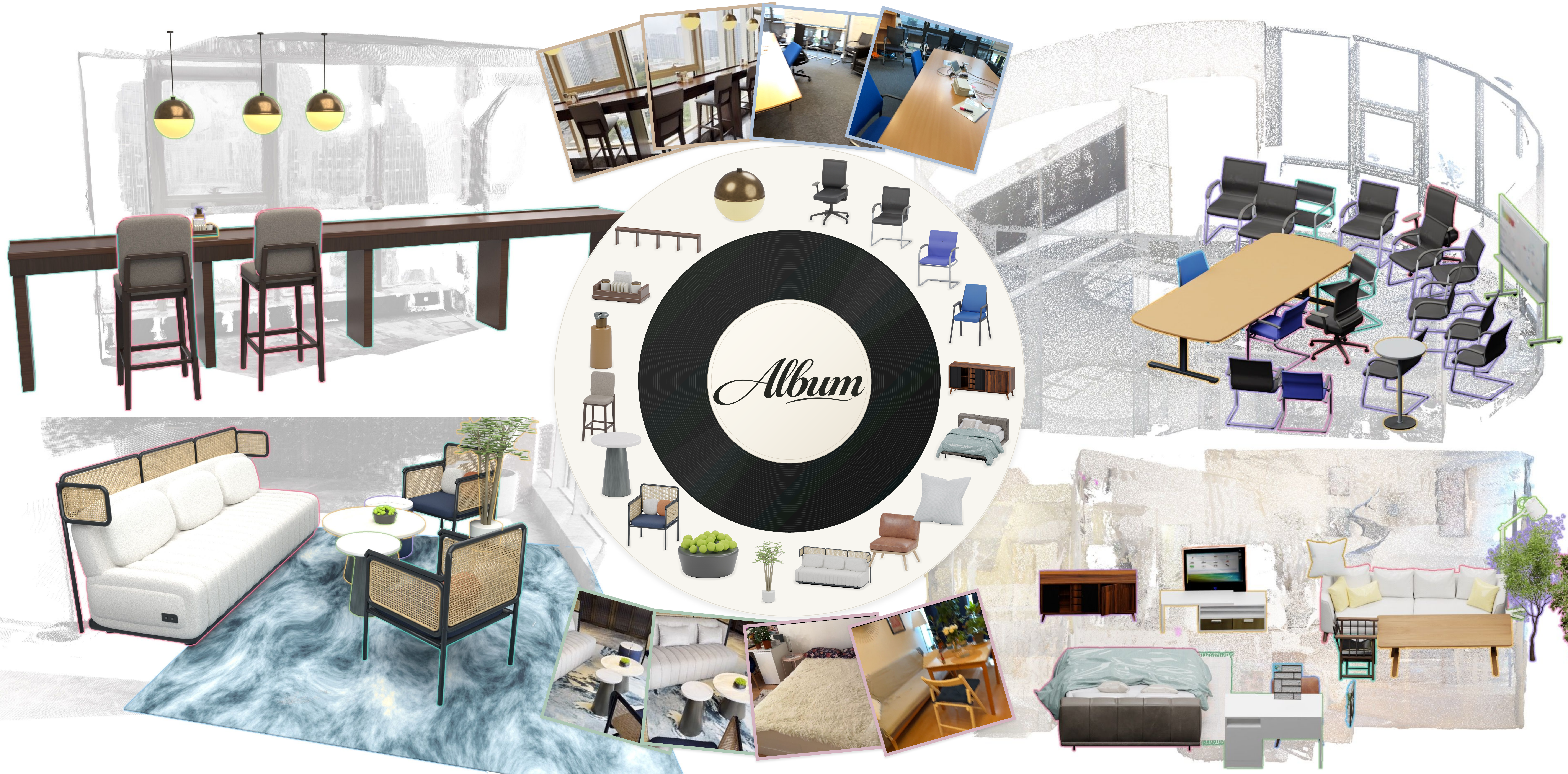}
    \captionsetup{hypcap=false}
    \captionof{figure}{
    \textbf{\methodname{} reconstructs scenes as separate assets from a customized library.} From multi-view RGB images, point prompts, and a library (center), the model retrieves and places each target asset. The scenes on the left are self-captured, while those on the right are from ScanNet++. Both use agent-generated asset libraries for retrieval and layout estimation.
    }
    \label{fig:teaser}
  \end{minipage}
  \par\vspace{22pt}
}
\makeatother
\maketitle
\begin{abstract}
We introduce \methodname{}, a feed-forward model for instance-level geometric reconstruction from multi-view RGB images, point prompts, and an asset library.
Each reconstructed object is represented by a library asset placed in a shared scene coordinate frame using predicted 7-DoF pose (translation, rotation, and scale).
The network unifies asset retrieval and layout estimation in one model for instance-level spatial understanding.
The model aggregates multi-view visual and geometric features into a shared instance representation for asset retrieval and layout estimation. It matches this representation with candidate references to select an asset, then uses the selected asset’s canonical references to estimate its layout.
Inference requires no per-scene optimization, and scene and asset features can be reused across queries.
This reference-based design allows users to replace the asset library at inference time without fine-tuning the model.
To train the model, we augment existing datasets with 6,961 curated textured assets and 100K constructed scene layouts.
On ALBUM-Bench, our method improves exact-asset recognition over retrieval baselines and layout accuracy over generative and pose-estimation baselines.
On Scan2CAD, given ground-truth point prompts and scene-specific CAD candidates, our model achieves 42.7\% class-averaged and 48.4\% instance-averaged alignment accuracy.
Qualitative results on Replica, 3D-FRONT, and ScanNet++ further demonstrate generalization to unseen scenes and assets with user-provided libraries.
\end{abstract}

\section{Introduction}
\label{sec:intro}

Learning-based prediction has changed how scenes are reconstructed from images.
Classical structure-from-motion and multi-view stereo recover geometry through correspondence and geometric estimation~\cite{SfM-Revisited,PixelwiseMVS,MVSNet}, while NeRF and Gaussian splatting optimize scene representations for individual captures~\cite{NeRF,3DGaussianSplatting}.
DUSt3R~\cite{DUSt3R} and subsequent models~\cite{MASt3R,Fast3R,VGGT} move more computation into networks trained on large collections of observations and geometry.
Their core outputs describe surfaces and appearance but do not explicitly identify complete, reusable objects and their spatial layouts.
We continue this progression by extending learned prediction to instance-level reconstruction.

Instance-level reconstruction represents a scene through individual objects and their layouts, using either retrieved assets~\cite{ROCA,SPARC,DiffCAD,ZeroCAD} or generated geometry~\cite{SAM3D,FIRE3D}.
Retrieval preserves the asset's complete source geometry, including unobserved surfaces, together with its materials and any existing part hierarchy and articulation joints.
The library supplies these reusable models, leaving perception to identify and locate their instances.
Existing approaches incorporate multi-view optimization~\cite{Vid2CAD}, retrieval and alignment from reconstructed geometry~\cite{FastCAD}, or broader scene-construction workflows~\cite{LiteReality,LiteReality-Agent}.
We study a direct mapping from multi-view RGB observations to asset identities and layouts, with the library supplied as an input.

Learning this mapping requires identifying an object from partial observations and estimating its layout relative to the canonical frame of the selected asset. Both tasks must use the supplied asset references so that the model can handle changes to the library.
These requirements motivate a shared observation representation that supports both reference matching and asset-conditioned layout.
Training requires annotations that link each object’s multi-view observations to its source asset and scene layout. We therefore develop the model together with a dataset construction pipeline that provides these links.

We introduce \methodname{}, a feed-forward model that retrieves and places assets from unposed multi-view RGB images, point prompts, and an external library (\cref{fig:teaser}).
A point in any input view specifies each target.
A multi-view encoder aggregates its appearance and geometric evidence into instance tokens, with auxiliary mask supervision encouraging consistent target association across views.
A shared matcher compares each candidate asset’s rendered references with the target’s instance tokens and predicts a matching score.
The layout decoder takes the same instance tokens and the selected asset’s canonical renders with surface-position maps as input, and predicts translation, rotation, and uniform scale.
Both branches use the same instance tokens, with asset references supporting identity matching and providing the canonical geometry for layout estimation.
At inference, the model retrieves and places each target in a single forward pass.
Users can replace or extend the library without retraining. Scene features can be reused across target queries, and asset reference features can be cached across observations.

To scale training, we assemble a heterogeneous training corpus from multiple existing scene datasets and complement them with our own asset collection and scene construction pipeline.
The combined sources provide variation in object identity, appearance, configuration, and visibility for learning associations between observations and assets.
Our curated collection contains 6,961 textured assets across 97 categories, drawn from our own collections, Artiverse~\cite{Artiverse}, and InternScenes~\cite{InternScenes}.
Using base layouts and camera trajectories from ASE~\cite{AriaSyntheticEnvironments}, we additionally construct 100,414 furnished scene layouts.
Our rendering pipeline links multi-view observations to instance masks, exact asset identities, and spatial layouts.
These constructed scenes add controlled variation and exact asset-level annotations to the training corpus.

We evaluate the complete retrieval and layout estimation task on ALBUM-Bench, comprising 400 held-out scenes and 1,600 targets.
A prediction succeeds jointly when it retrieves the exact annotated asset and places it with diameter-normalized ADD-S below 0.1.
\methodname{} achieves 63.50\% joint success across all targets and 63.71\% on the 824 targets whose assets are unseen during training.
Separate retrieval and layout evaluations diagnose the two components, while data-subset experiments show that increasing ALBUM-Train improves both unseen-asset recognition and layout.
We further evaluate CAD alignment on Scan2CAD and demonstrate reconstruction with external and newly created asset libraries.

Our contributions are as follows:
\begin{itemize}
    \item We introduce \methodname{}, a feed-forward model for joint asset retrieval and layout estimation from unposed multi-view images, point prompts, and an external asset library.
    \item We develop a shared matcher for asset retrieval and a layout decoder conditioned on canonical asset geometry. Both use the same instance tokens and support changes to the asset library without retraining.
    \item We assemble multi-source training data and supplement them with 100,414 constructed layouts from 6,961 curated assets, providing linked instance, identity, and layout supervision for scaling instance-level reconstruction.
\end{itemize}

\begin{figure*}[!t]
\centering
\includegraphics[width=\linewidth]{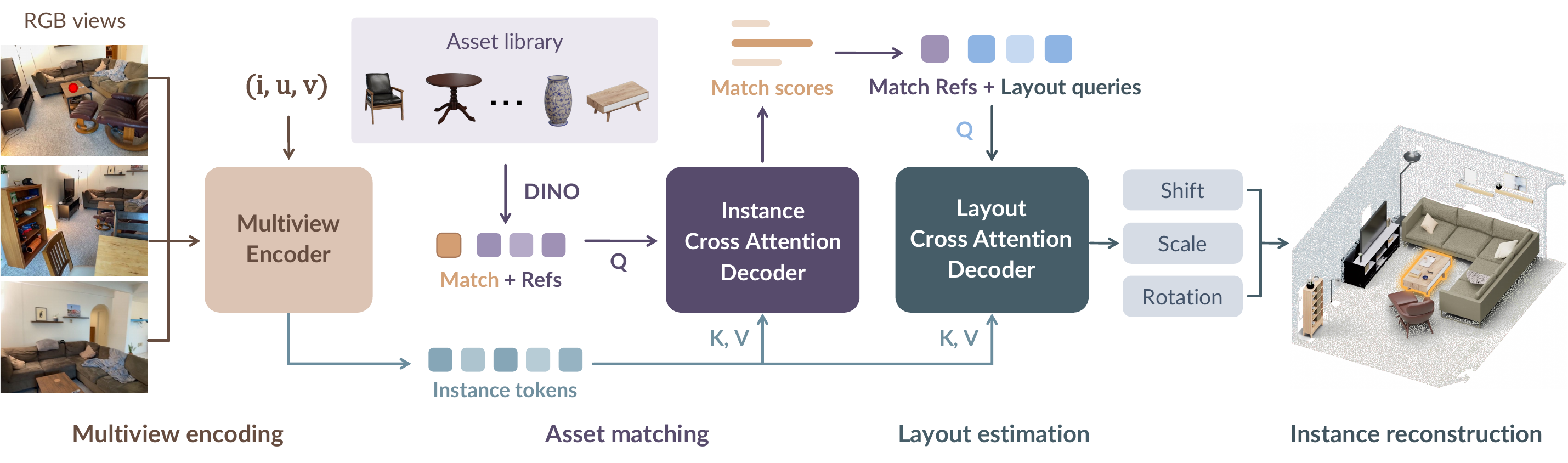}
\caption{\textbf{Overview of \methodname{}.}
Given a point query in any input image, the model retrieves the target's asset and estimates its layout in three stages.
\textbf{Multiview encoding} (\cref{sec:memory}) aggregates the target's appearance and geometric evidence into target-conditioned instance tokens.
\textbf{Asset matching} (\cref{sec:matching}) compares candidate references against these tokens and selects an asset.
\textbf{Layout estimation} (\cref{sec:layout}) attends to the same tokens, conditioned on the selected asset's canonical RGB renders and position and direction maps, to predict its layout.}
\label{fig:pipeline}
\end{figure*}

\section{Related Work}
\label{sec:related_work}
\paragraph{Fine-grained Geometric Reconstruction.}
Fine-grained reconstruction represents scenes through surface samples, depth, or continuous geometry and appearance fields.
Classical SfM~\cite{SfM-Revisited} and multi-view stereo, including pixelwise view selection~\cite{PixelwiseMVS} and MVSNet~\cite{MVSNet}, recover these representations through correspondence and geometric estimation.
NeRF~\cite{NeRF} and Gaussian splatting~\cite{3DGaussianSplatting} instead optimize radiance representations for novel-view synthesis.
A central development has been moving reconstruction operations into learned predictors.
DUSt3R~\cite{DUSt3R} directly regresses pairwise point maps, with global alignment used for larger image collections; MASt3R~\cite{MASt3R} strengthens the correspondence representation, and Fast3R~\cite{Fast3R}, VGGT~\cite{VGGT}, and VGGT-$\Omega$~\cite{VGGT-Omega} jointly process multiple views.
This learned interface has been extended to additional geometric inputs~\cite{MapAnything}, alternative depth and coordinate formulations~\cite{DepthAnything3,Pi3,MoGe,MoGe2}, sequential observations~\cite{CUT3R,StreamVGGT,TTT3R,R3}, and generative priors~\cite{Mix3R,GenRecon}.
These advances establish direct geometric prediction as an effective basis for reconstruction.
Their core representations do not, by themselves, identify complete reusable objects and their canonical frames.
Our work applies the data-driven prediction approach to this instance-level representation, learning asset identity and layout.

\paragraph{Instance-level Geometric Reconstruction.}
Instance-level reconstruction organizes a scene into assets with separate geometry and layouts.
Generative methods recover object geometry~\cite{Gen3DSR,SceneComplete,SAM3D,3D-Fixer}, incorporating part structure~\cite{PartCrafter}, object interactions~\cite{MIDI}, or joint shape-and-layout prediction~\cite{SceneGen,CAST,CoLa3D,CUPID}.
RGB-D and multi-view observations provide further constraints on object recovery~\cite{RecGen,MV-SAM3D,ShapeR,WorldSculpt}.
Interactive reconstruction adds articulation and simulation compatibility~\cite{URDFormer,ACDC,MetaScenes} through retrieval and assembly~\cite{LiteReality}, agentic refinement~\cite{LiteReality-Agent}, or feed-forward generation~\cite{FIRE3D}.
Our model retrieves reusable geometry from a supplied library, retaining source materials and structure.

\paragraph{Object Pose and Layout Estimation.}
Layout estimation recovers object rotation, translation, and scale.
CAD alignment methods estimate these from a single image~\cite{ROCA,SPARC,DiffCAD,ZeroCAD}, multi-view constraints~\cite{Vid2CAD}, or reconstructed geometry~\cite{FastCAD}.
For novel objects, MegaPose~\cite{MegaPose} and FoundationPose~\cite{FoundationPose} use render-and-compare refinement, while GigaPose~\cite{GigaPose} and FoundPose~\cite{FoundPose} match image features to rendered templates.
SAM-6D~\cite{SAM6D} combines segmentation with 3D correspondence matching from RGB-D observations.
Joint generative methods predict layouts alongside object shapes~\cite{MIDI,SAM3D}.
Our model predicts 7-DoF layouts from multi-view RGB in one pass, conditioned on canonical asset references and sharing instance tokens with retrieval.

\section{Method}
\label{sec:method}

\methodname{} jointly retrieves and places assets
from unposed multi-view images and an external asset library.
Given images $\mathcal I=\{I_i\}_{i=0}^{V-1}$, library $\mathcal A=\{A_k\}_{k=1}^{K}$,
and a point query $p=(i,u,v)$ specifying a target at pixel $(u,v)$ in input view $i$,
the model predicts its asset identity and layout:
\begin{equation}
(\hat k,\hat{\mathbf t},\hat s,\hat R)=f_\theta(\mathcal I,p,\mathcal A)
\label{eq:task}
\end{equation}
Here, $\hat k\in\{1,\ldots,K\}$ indexes the retrieved asset $A_{\hat k}$, and $(\hat{\mathbf t},\hat s,\hat R)$ specify its translation, uniform scale, and rotation.
Queries may originate from different input views. All predicted layouts are expressed in the camera frame of the first input image $I_0$, which serves as the coordinate anchor.
The model encodes the target’s multi-view observations into instance tokens. It then uses these tokens to match candidate assets and estimate the selected asset’s layout (\cref{fig:pipeline}).
At inference, sampled point queries can be processed in batches using shared scene features; asset reference features are cached across observations.

\subsection{Multiview Encoding}
\label{sec:memory}

The point query specifies a target in one view, while evidence needed to identify and place it may be distributed across other views.
We concatenate spatially aligned appearance features from SAM~\cite{SAM3} and geometric features from Depth Anything 3 (DA3)~\cite{DepthAnything3}, then fuse them through a learned projection:
\begin{equation}
F_i=\operatorname{Fuse}(F_i^{\mathrm{SAM}},F_i^{\mathrm{DA3}})
\label{eq:scene-feature-fusion}
\end{equation}
Following SAM-V~\cite{SAM-V}, we first encode the point prompt using SAM’s frozen prompt encoder. We then enrich this embedding through cross-attention with the DA3 camera token $c_i$ and the local geometric feature $F_i^{\mathrm{DA3}}(u,v)$. The resulting query $q$ carries view and local geometry information into the multi-view encoder:
\begin{equation}
(T,h)=\mathcal E_\theta(q,[F_0;\ldots;F_{V-1}])
\label{eq:instance-memory}
\end{equation}
Here, $[\cdot;\cdot]$ denotes token concatenation.
Through two-way attention, the encoder exchanges information between two sets of tokens: the prompt and learned output tokens, and the multi-view spatial tokens. It produces instance tokens $T$ and a target summary $h$. Both decoders attend to $T$, while $h$ conditions their queries on the target.
Auxiliary multi-view mask supervision encourages these features to associate observations of the same object across views.

\subsection{Asset Matching}
\label{sec:matching}

We identify the target by comparing its instance tokens with rendered candidate references through a matcher shared across assets.
For each asset \(A_k\), we encode its canonical-view renders with DINOv3~\cite{DINOv3} and add viewing-direction embeddings to obtain reference tokens \(Z_k\).
The matcher produces a compatibility score and selects the highest-scoring asset:
\begin{align}
a_k&=\mathcal D_\theta(Z_k,T,h)
\label{eq:shared-matching}
\\
\hat k&=\operatorname*{arg\,max}_{k}a_k
\label{eq:asset-selection}
\end{align}
\noindent We prepend a learnable match token to \(Z_k\) and add \(h\) to each token in this sequence. These tokens attend to the instance tokens \(T\) through cross-attention, while self-attention exchanges information among the reference tokens and the match token.
A shared linear head converts the updated match token into $a_k$.
Scoring candidates through their reference content allows the library to be extended or replaced without updating network weights.
The layout decoder then combines the selected asset's canonical geometry with the same instance tokens to estimate its layout.

\subsection{Layout Estimation}
\label{sec:layout}

We represent each object's layout by a 7-DoF similarity transform, comprising translation, rotation, and uniform scale.
We center each asset mesh $\mathcal M_k$ at its bounding-box center and normalize its longest bounding-box side to one.
The predicted transform maps canonical mesh vertices into the camera frame of input image $I_0$:
\begin{equation}
\hat{\mathbf x}=\hat s\hat R\mathbf x+\hat{\mathbf t},
\quad \mathbf x\in\mathcal M_{\hat k}
\label{eq:layout-transform}
\end{equation}
Under this normalization, \(\hat s\) gives the predicted physical length of the asset’s longest bounding-box side in meters. To relate surfaces to canonical geometry, we supplement RGB references with explicit surface coordinates.
Inspired by render-and-compare pose estimation~\cite{FoundationPose}, we augment three canonical RGB renders with pixel-aligned surface-position and viewing-direction maps, both expressed in that frame.
A trainable ViT encodes these inputs into geometry tokens $G_k$, linking reference appearance to canonical surface coordinates.
The layout decoder uses geometry tokens and learned layout queries to attend to the instance tokens \(T\), with \(h\) providing target-specific conditioning:
\begin{equation}
(\hat{\mathbf t},\hat s,R^0)=\mathcal P_\theta(G_{\hat k},T,h)
\label{eq:layout-decoding}
\end{equation}
It predicts translation, scale, and a base rotation $R^0$ parameterized by a continuous 6D representation~\cite{RotationRepresentations}.
To resolve orientation ambiguity, we generate rotation hypotheses from \(R^0\). We refine and score each hypothesis using the instance tokens and updated geometry tokens, then select the highest-scoring rotation as \(\hat R\).
The hypothesis construction and scoring procedure are detailed in the Appendix.

\subsection{Joint Training}
\label{sec:overall}
\label{sec:loss}
We jointly train asset matching, layout estimation, and auxiliary mask prediction:
\begin{equation}
\mathcal L=\mathcal L_{\mathrm{asset}}
+\lambda_{\mathrm{mask}}\mathcal L_{\mathrm{mask}}
+\lambda_{\mathrm{layout}}\mathcal L_{\mathrm{layout}}
\label{eq:total-loss}
\end{equation}
For a query with ground-truth asset $k^\star$, the asset loss is cross-entropy over a candidate set $\mathcal C$ containing $k^\star$:
\begin{equation}
\mathcal L_{\mathrm{asset}}=-\log
\frac{\exp(a_{k^\star})}
{\sum_{k\in\mathcal C}\exp(a_k)}
\label{eq:asset-loss}
\end{equation}
We average this loss over target queries.
The mask loss combines binary cross-entropy and Dice losses; the layout loss supervises translation, scale, and symmetry-aware orientation.
We set $\lambda_{\mathrm{mask}}=0.2$ and $\lambda_{\mathrm{layout}}=2$; full loss definitions are provided in the Appendix.
These objectives jointly shape the instance tokens used by both branches.
We freeze the SAM image and prompt encoders, together with the DA3 and DINOv3 backbones. We jointly train the feature fusion module, instance encoder, matching and layout decoders, and the ViT that encodes canonical renders.

During training, the layout decoder receives the ground-truth asset $k^\star$ in place of $\hat k$ in \cref{eq:layout-decoding}.
At inference, it uses the retrieved asset, so reconstruction success requires both correct identification and layout.
The model produces these predictions in a single forward pass, optional geometric refinement can use the predicted layouts as initialization.

\section{Experiments}
\label{sec:experiments}
We evaluate whether \methodname{} can both identify a library asset and place it correctly from multi-view observations. After describing the training data and implementation, we report joint success on ALBUM-Bench and analyze retrieval and layout separately (\cref{sec:in-domain}). We then evaluate CAD retrieval and alignment on Scan2CAD (\cref{sec:ood-evaluation}), examine the effects of training data and model components (\cref{sec:ablation}), and demonstrate reconstruction with external and generated asset libraries (\cref{sec:qualitative-applications}).

\begin{figure}[t]
\centering
\includegraphics[width=0.47\textwidth]{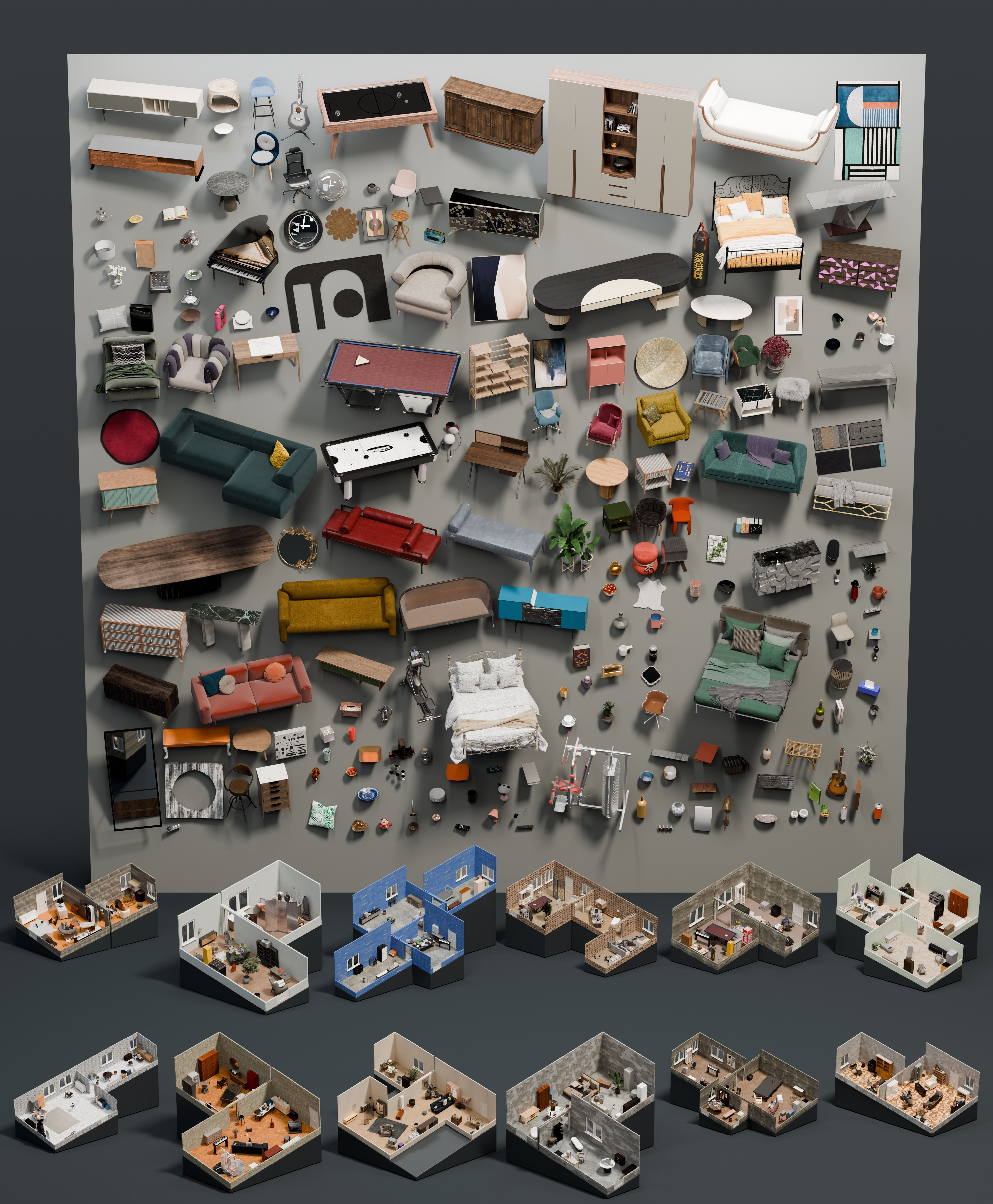}
\caption{\textbf{ALBUM-Train assets and scenes.} Top: library assets. Bottom: scenes with varied layouts.}
\label{fig:data}
\end{figure}

\paragraph{Training data.}
We combine ALBUM-Train with five existing synthetic scene datasets, including InternScenes~\cite{InternScenes}, WorldSimReady~\cite{WorldSimReady}, SceneSmith~\cite{SceneSmith}, ProcTHOR~\cite{ProcTHOR}, and RoboCasa~\cite{robocasa365} to train instance-level asset retrieval and layout estimation.
The combined corpus provides diverse object appearances and scene configurations for learning the association between multi-view observations, asset identities, and spatial layouts.
ALBUM-Train complements the existing sources with controlled variation in object layout, visibility, and scene appearance, while retaining exact links to the source assets.

To construct ALBUM-Train, we assign each asset a unique identity and a canonical frame, assemble scenes using ASE-derived layouts~\cite{AriaSyntheticEnvironments}, and render multi-view observations with instance and layout annotations (\cref{fig:data}).
During scene construction, we enforce geometric and support constraints, vary materials and lighting, and balance how frequently each asset appears.
The pipeline produces 100,414 furnished layouts from 6,961 assets across 97 categories, including 2,725 articulated objects with part and joint metadata.
All variants of a base scene remain in the same split.
Construction details and corpus statistics are in the Appendix.

\paragraph{Implementation details.}
Each synthetic training sample contains 4--16 views and 1--8 target instances, with one point query per instance. The targets share a pool of 20 candidate assets that includes their ground-truth assets. Real-data queries contain one target instance. We train for 150,000 updates and introduce the Scan2CAD training split with white-mesh CAD references at update 120,000 to adapt matching to untextured CAD models.

\begin{figure}[!t]
\centering
\includegraphics[width=\linewidth]{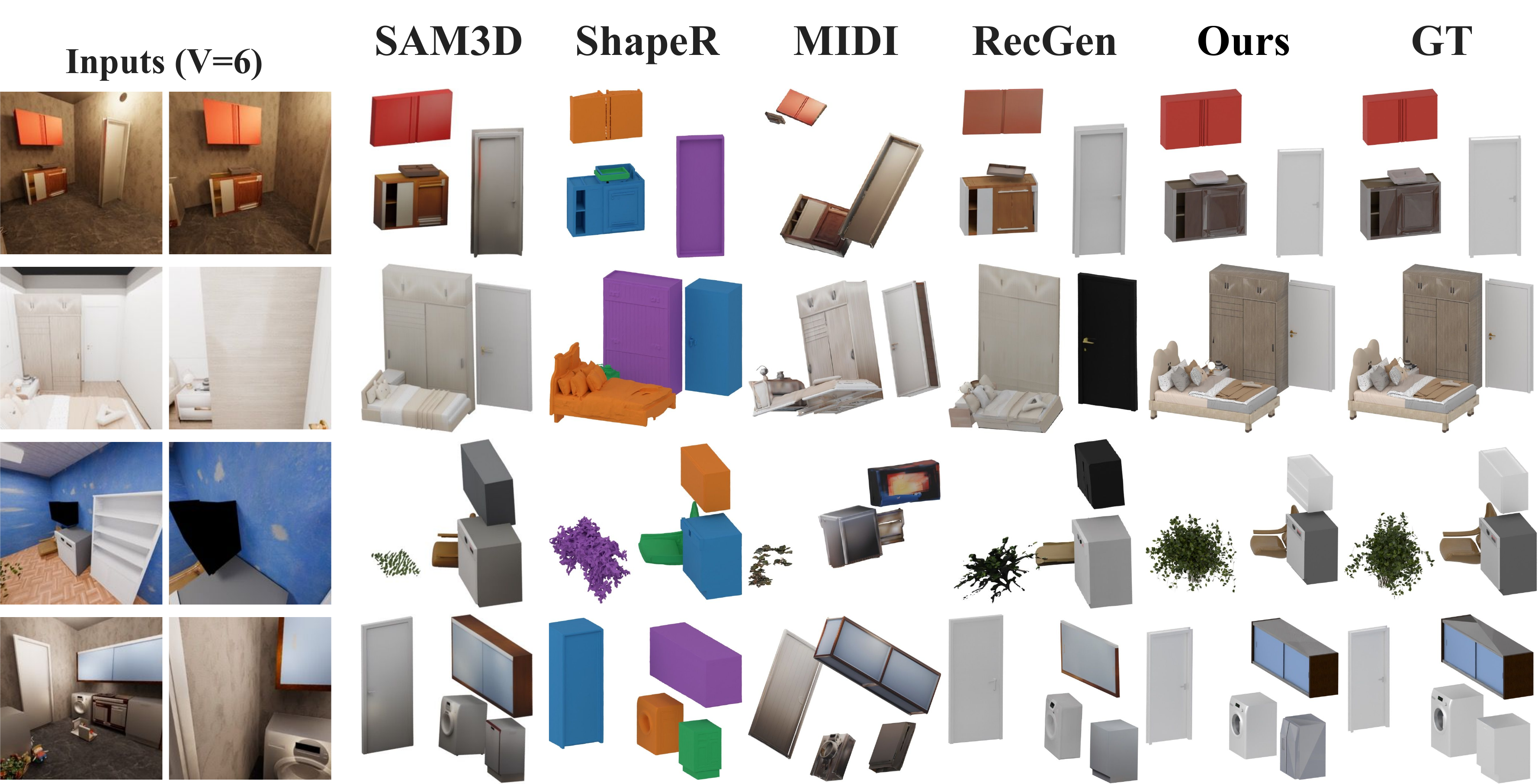}
\caption{\textbf{Comparison with generative reconstruction. } Four scenes compare geometry, appearance, and layout. Our method uses six views and preserves asset geometry and materials.}
\label{fig:qualitative}
\end{figure}

\begin{table}[!t]
\centering
\caption{\textbf{Joint retrieval and layout estimation on ALBUM-Bench.} A prediction succeeds only if it retrieves the exact asset and achieves ADD-S below 0.1. Both subsets use four RGB views, one point query per target, and 200 candidates per scene.}
\label{tab:joint-success}
\small
\begin{tabular*}{\linewidth}{@{\extracolsep{\fill}}ccc@{}}
\hline
Evaluation subset & Targets & Joint success \\
\hline
All targets & 1,600 & 63.50\% \\
Unseen-asset targets & 824 & 63.71\% \\
\hline
\end{tabular*}
\end{table}

\begin{table}[!t]
\centering
\caption{\textbf{Unseen-asset retrieval on ALBUM-Bench.} All methods use four views and identical 200-candidate pools for 824 targets whose scenes and asset identities are excluded from task training. Top-1/Top-5 report exact-asset accuracy (\%). Class and instance averages weight categories and targets equally, respectively. Shading marks \colorbox{bestresult}{best} and \colorbox{secondresult}{second-best} results.}
\label{tab:private-retrieval}
\scriptsize
\setlength{\tabcolsep}{3pt}
\resizebox{\columnwidth}{!}{%
\begin{tabular}{@{}c*{10}{c}@{}}
\toprule
Method & \multicolumn{7}{c}{Per-category Top-1 (\%) $\uparrow$} & Class avg. & \multicolumn{2}{c}{Instance avg.} \\
\cmidrule(lr){2-8}\cmidrule(lr){9-9}\cmidrule(l){10-11}
 & Cabinet & Chair & Table & Bed & Wall art & Doors & Other & Top-1 $\uparrow$ & Top-1 $\uparrow$ & Top-5 $\uparrow$ \\
\midrule
Targets & 148 & 76 & 87 & 48 & 84 & 44 & 337 & \textemdash & 824 & 824 \\
\midrule
OpenShape~\cite{OpenShape} & 25.68 & 63.16 & 49.43 & 41.67 & 38.10 & 59.09 & 50.74 & 46.84 & 45.87 & 76.58 \\
Uni3D~\cite{Uni3D} & 6.76 & 48.68 & 19.54 & 12.50 & 4.76 & 15.91 & 27.60 & 19.39 & 21.12 & 44.78 \\
ROCA~\cite{ROCA} & 2.03 & 5.26 & 12.64 & 2.08 & 0.00 & 0.00 & 3.86 & 3.70 & 3.88 & 17.48 \\
HOC-Search~\cite{HOCSearch} & 18.92 & 57.89 & 48.28 & 39.58 & 2.38 & 20.45 & 24.33 & 30.26 & 27.43 & 44.30 \\
CNOS~\cite{CNOS} & \secondscore{31.76} & \secondscore{80.26} & \secondscore{65.52} & \secondscore{50.00} & \secondscore{60.71} & \secondscore{65.91} & \secondscore{57.86} & \secondscore{58.86} & \secondscore{56.31} & \secondscore{82.52} \\
\cmidrule(lr){1-11}
Ours & \bestscore{49.32} & \bestscore{97.37} & \bestscore{83.91} & \bestscore{66.67} & \bestscore{83.33} & \bestscore{90.91} & \bestscore{69.14} & \bestscore{77.24} & \bestscore{72.21} & \bestscore{93.45} \\
\bottomrule
\end{tabular}}

\end{table}

\subsection{ALBUM-Bench}
\label{sec:in-domain}

ALBUM-Bench contains 400 held-out scenes from five sources: our constructed layouts, InternScenes~\cite{InternScenes}, WorldSimReady~\cite{WorldSimReady}, SceneSmith~\cite{SceneSmith}, and ProcTHOR~\cite{ProcTHOR}.
Each scene contains four evaluation targets, giving 1,600 targets in total: 776 with assets seen during training and 824 unseen.
The unseen-asset subset covers 616 distinct assets across 301 scenes.
Each scene uses 200 candidate assets from its source library. We provide these candidates in the input format required by each method.
Our main evaluation uses 4 RGB views and 1 point query per target.
\paragraph{Joint reconstruction success.}
Our primary metric requires both stages of reconstruction to succeed: the prediction must retrieve the exact annotated asset and place it with diameter-normalized bidirectional ADD-S below 0.1.
We retain every evaluated target in the denominator and report results on both the full benchmark and the unseen-asset subset.
\methodname{} achieves 63.50\% joint success across all 1,600 targets and 63.71\% on the 824 unseen-asset targets (\cref{tab:joint-success}).
These results measure complete asset recovery and layout, including the effect of retrieval errors on the final reconstruction.
The following analyses examine asset recognition and geometric layout separately.

\paragraph{Retrieval analysis.}
\label{sec:private-retrieval}
To assess recognition of new asset identities, we evaluate retrieval on the 824 unseen-asset targets.
Top-1 and Top-5 measure whether the annotated asset ranks first or among the five highest-scoring candidates, respectively, with all targets retained in the denominator.
All retrieval methods use four scene views.
CNOS~\cite{CNOS} and ROCA~\cite{ROCA} receive ground-truth masks; OpenShape~\cite{OpenShape} and Uni3D~\cite{Uni3D} compare masked image crops with candidate point-cloud embeddings and average the matching scores across views. HOC-Search~\cite{HOCSearch} additionally uses depth, masks, and calibrated cameras.
Our model receives one point query per target. The baselines use their public released weights.
This setting tests retrieval of unseen assets within the training domains.

\methodname{} reaches 72.21\% Top-1 and 93.45\% Top-5, compared with 56.31\% and 82.52\% for CNOS, the strongest retrieval baseline (\cref{tab:private-retrieval}).
The unseen candidates enter through rendered references without updating model weights.
These results complement joint success by measuring retrieval independently of layout.

\begin{table}[t]
\centering
\caption{\textbf{Layout estimation on 1,600 ALBUM-Bench targets.} $V$ denotes the number of RGB input views. ADD-S is diameter-normalized surface error. ICP-Rot measures evaluation-only corrective rotation, without refining the scored meshes. ADD-S@0.1 is the success fraction; Rot-AUC@30 summarizes rotation accuracy up to $30^\circ$. Both are reported in $[0,1]$. Our two rows share a checkpoint. Baselines use DA3; $^\ddagger$MIDI uses a global similarity from DA3; $^\dagger$pose estimators also receive ground-truth CADs and sizes. Colors mark \colorbox{bestresult}{best} and \colorbox{secondresult}{second-best} results.}
\label{tab:private-layout}
\scriptsize
\setlength{\tabcolsep}{2pt}
\renewcommand{\arraystretch}{1.12}
\resizebox{\columnwidth}{!}{%
\begin{tabular}{@{}ccccccc@{}}
\toprule
Method & $V$ & \shortstack{AABB IoU $\uparrow$} & \shortstack{ICP-Rot ($^\circ$)$\downarrow$} & \shortstack{ADD-S $\downarrow$} & \shortstack{ADD-S@0.1 $\uparrow$} & \shortstack{Rot-AUC@30$^\circ$ $\uparrow$} \\
\midrule
SAM3D~\cite{SAM3D} & 1 & 0.2407 & 16.97 & 0.2979 & 0.3331 & 0.6088 \\
MV-SAM3D~\cite{MV-SAM3D} & 4 & 0.2670 & 16.06 & 0.2497 & 0.3894 & 0.5987 \\
MIDI$^\ddagger$~\cite{MIDI} & 1 & 0.1290 & 47.71 & 0.4909 & 0.1131 & 0.1174 \\
Mira-Scene~\cite{MiraScene} & 1 & 0.2295 & 20.84 & 0.2925 & 0.3438 & 0.5717 \\
\midrule
FoundationPose$^\dagger$~\cite{FoundationPose} & 1 & 0.3074 & 26.46 & 0.2925 & 0.3669 & 0.5672 \\
MegaPose$^\dagger$~\cite{MegaPose} & 1 & 0.2496 & 36.22 & 0.5431 & 0.2850 & 0.3866 \\
\midrule
Ours & 1 & \secondscore{0.4114} & \secondscore{14.88} & \secondscore{0.2241} & \secondscore{0.6063} & \secondscore{0.7305} \\
Ours-MV & 4 & \bestscore{0.5371} & \bestscore{9.74} & \bestscore{0.1289} & \bestscore{0.7688} & \bestscore{0.8039} \\
\bottomrule
\end{tabular}}
\end{table}

\paragraph{Layout analysis.}
We evaluate geometric layout on all 1,600 targets, including both seen and unseen assets.
We evaluate the geometry and layout of the predicted meshes without requiring an exact asset match.
We compare with SAM3D~\cite{SAM3D}, MV-SAM3D~\cite{MV-SAM3D}, MIDI~\cite{MIDI}, Mira-Scene~\cite{MiraScene}, FoundationPose~\cite{FoundationPose}, and MegaPose~\cite{MegaPose}, using their released weights. We provide the baselines with ground-truth visible masks and metric geometry estimated by DA3 from the RGB inputs. FoundationPose and MegaPose also receive the exact CAD model and its physical size.

We report AABB IoU and diameter-normalized bidirectional ADD-S on the original placed meshes, together with the fraction satisfying ADD-S below 0.1.
For orientation analysis, ICP-Rot measures the corrective rotation estimated by ICP, and Rot-AUC@30 aggregates these errors up to \(30^\circ\). ICP is used only for evaluation and does not modify the meshes scored by IoU or ADD-S.
Additional views improve all five metrics with fixed weights and candidate pools (\cref{tab:private-layout}).
Four-view input raises ADD-S@0.1 by 16.25 percentage points and reduces mean ADD-S from 0.2241 to 0.1289.
Ours-MV outperforms all six baselines across the reported metrics. It achieves 76.88\% ADD-S@0.1, compared with 38.94\% for MV-SAM3D, while reaching an AABB IoU of 0.5371 and a mean ICP-Rot of \(9.74^\circ\).
\cref{fig:qualitative} compares our reconstructions with SAM3D~\cite{SAM3D}, ShapeR~\cite{ShapeR}, MIDI~\cite{MIDI}, and RecGen~\cite{RecGen} in shape, appearance, and layout.

\subsection{Scan2CAD}
\label{sec:ood-evaluation}
\begin{table}[t]
\centering
\caption{\textbf{CAD retrieval and alignment on Scan2CAD.} Accuracy (\%) requires the correct category and errors within 20\,cm, $20^\circ$, and 20\% scale. Ours uses four RGB views, ground-truth point prompts, and scene-specific CAD candidates, without ICP refinement. Shading marks \colorbox{bestresult}{best} and \colorbox{secondresult}{second-best} RGB-input results.}
\label{tab:scan2cad}
\setlength{\tabcolsep}{3pt}
\resizebox{\linewidth}{!}{%
\begin{tabular}{@{}c*{11}{c}@{}}
\toprule
Method & Bathtub & Shelf & Cabinet & Chair & Display & Sofa & Other & Table & Bin & Class & Instance \\
\midrule
Targets & 120 & 212 & 260 & 1093 & 191 & 113 & 410 & 553 & 232 & \textemdash & 3,184 \\
\midrule

ODAM~\cite{ODAM} & 24.2 & 12.3 & 13.1 & 42.8 & 36.6 & 28.3 & 0.0 & 31.1 & 42.2 & 25.6 & 29.2 \\
Vid2CAD~\cite{Vid2CAD} & 28.3 & 12.3 & 23.8 & 64.6 & \secondscore{37.7} & 26.5 & 6.6 & 28.9 & 47.8 & 30.7 & 38.6 \\
RayTran~\cite{RayTran} & 19.2 & \bestscore{34.4} & \secondscore{36.2} & 59.3 & 30.4 & \secondscore{44.2} & \secondscore{27.8} & \secondscore{42.5} & 31.5 & 36.2 & 43.0 \\
FastCAD~\cite{FastCAD} & \secondscore{35.0} & \secondscore{31.1} & 35.0 & \bestscore{71.5} & 4.2 & \bestscore{54.0} & 25.1 & \bestscore{48.8} & \secondscore{48.7} & \secondscore{39.3} & \secondscore{48.2} \\
\midrule
Ours & \bestscore{50.8} & 22.2 & \bestscore{37.7} & \secondscore{67.2} & \bestscore{40.3} & 28.3 & \bestscore{38.0} & 32.2 & \bestscore{67.7} & \bestscore{42.7} & \bestscore{48.4} \\
\bottomrule
\end{tabular}}
\end{table}

Following Vid2CAD~\cite{Vid2CAD}, we evaluate joint retrieval and layout estimation on the Scan2CAD~\cite{Scan2CAD} test scans, using the scene-specific ground-truth CAD candidate pool. Inputs are four target-specific RGB views and a point sampled inside the ground-truth object mask. Under the released evaluator, a prediction succeeds if its category is correct and its translation, symmetry-aware rotation, and scale errors are within 20\,cm, $20^\circ$, and 20\%; exact-CAD identity is evaluated separately. We use the Scan2CAD-adapted checkpoint described in the implementation details.

\methodname{} reaches 42.7\% class-averaged and 48.4\% instance-averaged alignment accuracy (\cref{tab:scan2cad}), exceeding FastCAD by 3.4 and 0.2 percentage points, respectively. Exact-CAD retrieval reaches 73.37\% Top-1 and 98.12\% Top-5 under the scene-specific candidate pool.

\subsection{Ablations}
\label{sec:ablation}
We examine how training data and the three model stages contribute to recognizing and placing unseen assets.
We evaluate all variants on the same 824 unseen-asset targets in 301 ALBUM-Bench scenes, using four RGB views and 200 candidates per scene (\cref{tab:component-ablations}).
We report retrieval and layout metrics to assess how each change affects asset identification and layout accuracy.

\begin{table}[t]
\centering
\caption{\textbf{Component and data ablations on unseen assets.} We evaluate the fixed-vocabulary classifier at 20,000 updates and all other variants at 30,000. The classifier replaces unified matching and ranks all 200 candidates, including unseen identities. Top-1 and Top-5 measure exact-asset accuracy (\%). We evaluate layouts using retrieved assets and report ICP-Rot in degrees and diameter-normalized ADD-S. The “w/o SAM + mask” variant removes both the SAM encoder and mask supervision.}
\label{tab:component-ablations}
\footnotesize
\setlength{\tabcolsep}{1.5pt}
\renewcommand{\arraystretch}{1.1}
\begin{tabular*}{\columnwidth}{@{\extracolsep{\fill}}c*{4}{c}@{}}
\toprule
Setting & \shortstack{Top-1 $\uparrow$} & \shortstack{Top-5 $\uparrow$} & \shortstack{ICP-Rot $\downarrow$} & \shortstack{ADD-S $\downarrow$} \\
\midrule
\textbf{Ours} & \textbf{55.83} & \textbf{85.32} & \textbf{14.29} & \textbf{0.1879} \\
Fixed-vocabulary classifier & 0.00 & 0.49 & 34.68 & 0.2323 \\
w/o layout references & 50.61 & 82.28 & 19.37 & 0.3575 \\
w/o SAM + mask & 26.82 & 61.04 & 25.84 & 0.2207 \\
w/o 50\% ALBUM-Train data & 49.27 & 80.34 & 18.65 & 0.3278 \\
w/o ALBUM-Train data & 45.15 & 69.66 & 30.20 & 0.4964 \\
\bottomrule
\end{tabular*}
\end{table}

\paragraph{Training data scale.}
To assess the contribution of ALBUM-Train, we retain 0\%, 50\%, or 100\% of its 100,414 constructed layouts while keeping the other five synthetic datasets fixed. Top-1 increases from 45.15\% to 49.27\% and 55.83\%, while mean ADD-S decreases from 0.4964 to 0.3278 and 0.1879. These improvements show the benefit of expanding scene and asset coverage under the same training budget.

\paragraph{Appearance features and mask supervision.}
Multiview encoding combines appearance and geometry and uses mask supervision to associate the queried target across views.
To assess the combined role of appearance features and cross-view mask supervision, we jointly remove the SAM image encoder and mask branch.
Top-1 decreases from 55.83\% to 26.82\%, and mean ADD-S increases from 0.1879 to 0.2207.
The drop in retrieval accuracy and increase in layout error support using appearance features and mask supervision to identify the target across views.
\begin{figure}[t]
\centering
\includegraphics[width=\columnwidth]{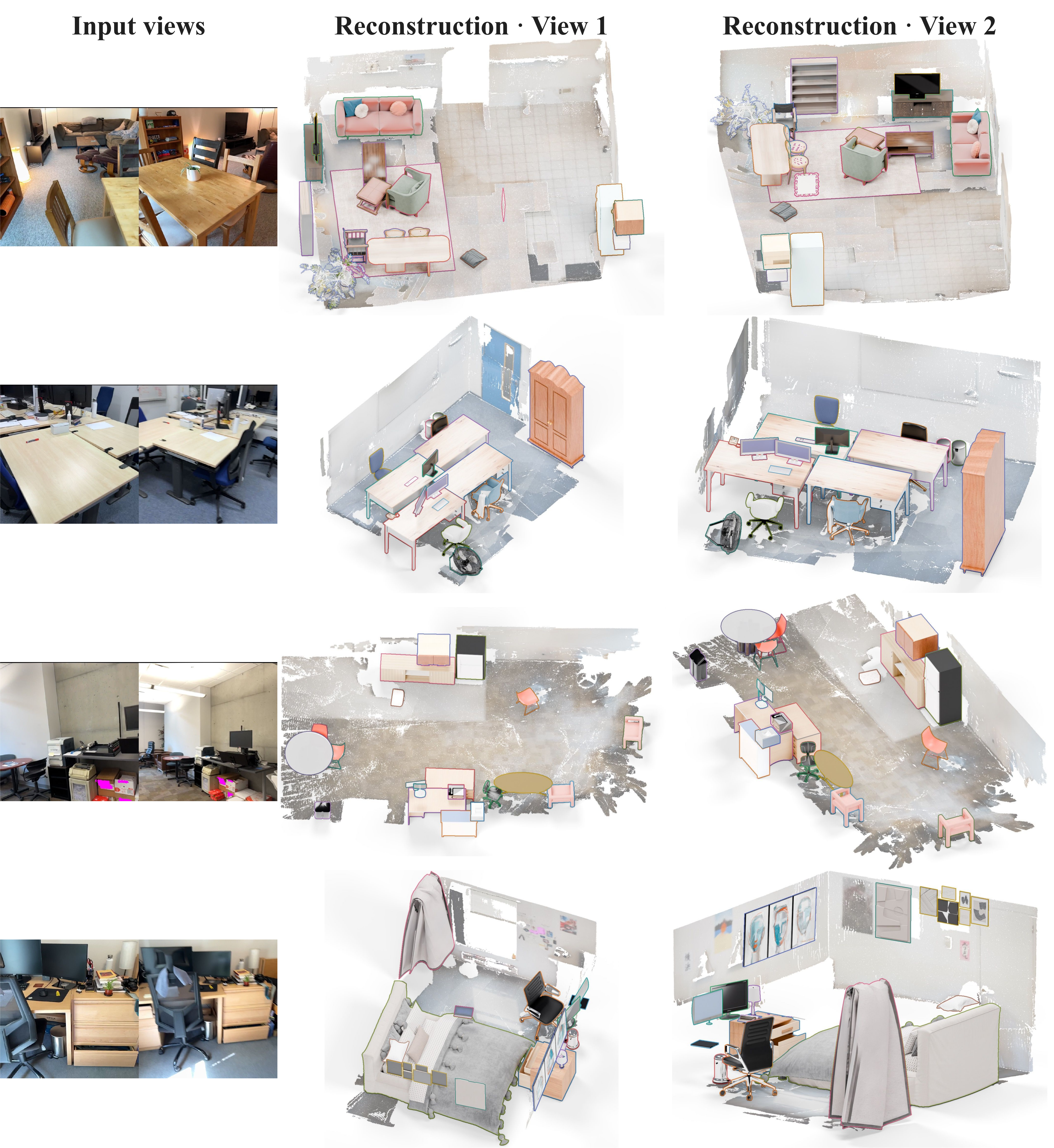}
\caption{\textbf{Reconstruction with substitute assets on ScanNet++.} Our method uses 16 RGB views and 200 candidate assets per target, preselected from our library using ScanNet++ semantic labels. When exact assets are unavailable, it retrieves similar substitutes and estimates their layouts. Each reconstruction is shown from two viewpoints. Sampled GT point clouds provide scene context.}
\label{fig:scannetpp}
\end{figure}

\paragraph{Reference-based asset matching.}
We replace the reference-based matcher with a fixed-vocabulary classifier over asset identities.
The classifier assigns one output row to each asset and scores candidates from the observed instance features alone.
We randomly initialize the rows for unseen assets and mask their logits during training.
At inference, all 200 candidates compete in the ranking.
On unseen assets, the classifier achieves 0.00\% Top-1 accuracy and 0.49\% Top-5 accuracy (4 of 824 targets).
Our shared matcher can score unseen assets by comparing their rendered references with the observed instance.

\paragraph{Asset-conditioned layout estimation.}
The layout decoder uses the selected asset’s geometry to relate the observed object to its canonical frame.
To test this conditioning, we remove the asset geometry tokens and let learned layout queries attend to the instance features alone.
Mean ADD-S increases from 0.1879 to 0.3575, supporting the use of canonical asset references for layout.
This ablation tests the complete geometry-reference input.

\subsection{Qualitative Results and Applications}
\label{sec:qualitative-applications}
We evaluate reconstruction with unseen ground-truth asset libraries, incomplete libraries requiring substitutes, and agent-created libraries.

\begin{figure}[t]
\centering
\includegraphics[width=\columnwidth]{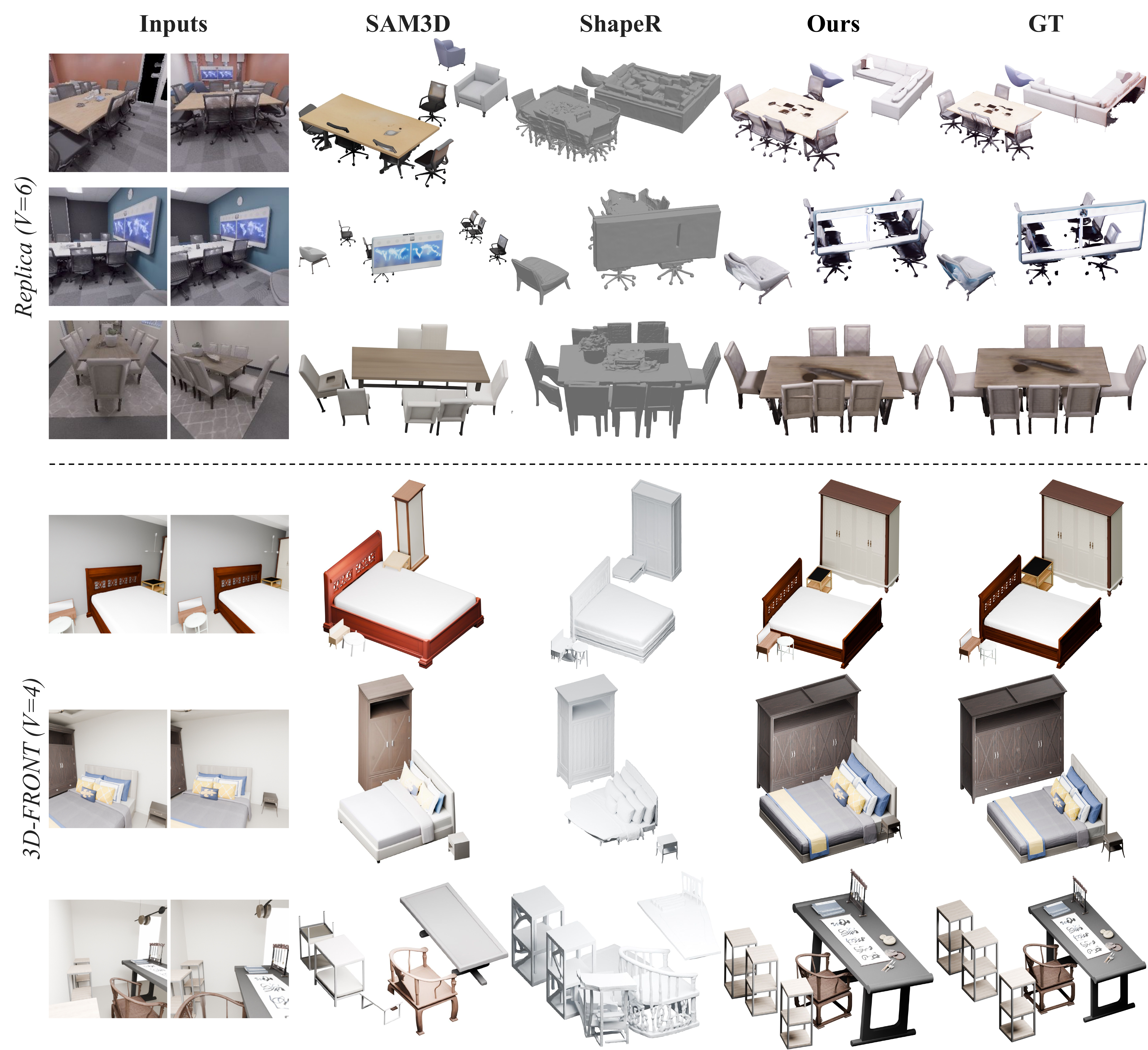}
\caption{\textbf{Reconstruction with unseen scenes and asset libraries.} Replica (top, six input views) and 3D-FRONT (bottom, four views) supply ground-truth asset libraries, with scenes and assets unseen during training. Network weights remain fixed.}
\label{fig:unseen}
\end{figure}

\paragraph{External libraries with corresponding assets.}
We use the ground-truth asset libraries of Replica and 3D-FRONT, with both the scenes and assets unseen during training, and keep the network weights fixed.
Replica uses six input views and 3D-FRONT uses four (\cref{fig:unseen}).
These results show transfer to unseen scenes and asset libraries without retraining. With GT assets available, our reconstructions preserve their geometry and materials and show higher visual fidelity than the compared generative methods.

\paragraph{Incomplete libraries and substitute assets.}
We next apply \methodname{} to ScanNet++ scenes using 16 RGB views and 200 candidate assets per target, preselected from our asset library using the target's ScanNet++ semantic label (\cref{fig:scannetpp}).
When exact assets are unavailable, the model retrieves visually similar or semantically related substitutes and estimates plausible layouts. Reconstruction fidelity is limited by the shapes and appearances in the supplied library.

\begin{figure}[t]
\centering
\includegraphics[width=\linewidth]{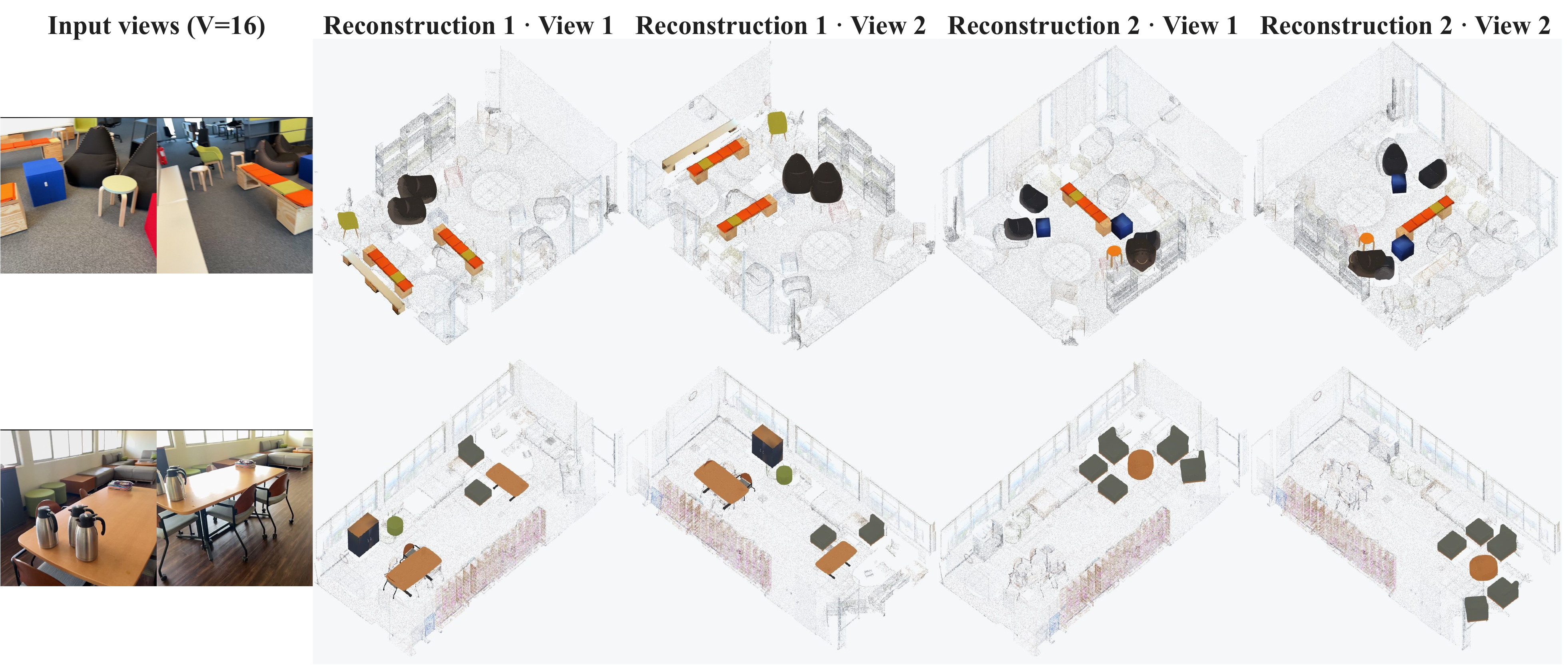}
\caption{\textbf{Reusing an agent-created library across observations.} \methodname{} retrieves and places assets created by GPT-6.1-Sol through rendered references without retraining. Each ScanNet++ scene shows reconstructions from two independent 16-frame sequences using the same library, each displayed from two viewpoints. Sampled ground-truth point clouds provide scene context.}
\label{fig:scannetpp-agent}
\end{figure}

\paragraph{Agent-created asset libraries.}
We use GPT-6.1-Sol to create a scene-specific asset library and supply its rendered references to \methodname{} without retraining (\cref{fig:scannetpp-agent}).
For each ScanNet++ scene, two independent 16-view sequences produce Reconstructions 1 and 2 using the same created library.
These examples demonstrate an agentic workflow: the agent creates the library, and \methodname{} retrieves and places its assets across observations without retraining.

\section{Conclusion}
\label{sec:conclusion}
We presented \methodname{}, a feed-forward model for instance-level reconstruction that retrieves assets from a user-supplied library and estimates their 7-DoF layouts from multi-view RGB images and point prompts. A shared matcher compares rendered asset references with instance tokens aggregated across views, and the selected asset's canonical renders condition layout estimation on the same tokens. Assets enter through their references, so the library can be replaced without retraining. Training augments existing datasets with 6,961 curated assets and 100,414 constructed layouts. On ALBUM-Bench, it improves recognition over retrieval baselines and layout over generative and pose-estimation baselines; it is also competitive with prior RGB-based CAD retrieval and alignment methods on Scan2CAD and generalizes to unseen scenes and libraries. Recovered objects keep their source geometry, materials, and available articulation.

\paragraph{Limitations and future work.}
Our training corpus and model capacity can be scaled further by incorporating more real-world datasets and increasing model size. Besides, we found overlapping or closely spaced instances can still confuse target identification, as occlusion and ambiguous local visual and geometric cues make point-to-instance association difficult. In the future, we will improve instance disambiguation alongside scaling and extend the method to longer videos, or streaming inference. We also aim to make it a tool for agentic 3D reconstruction, reducing reconstruction time and cost through asset retrieval and layout estimation.

\section*{Acknowledgments}
This work was supported by the National Natural Science Foundation of China (Grant No.~62606405).

\clearpage
\makeatletter\setlength{\@fptop}{0pt}\makeatother
\setcounter{page}{1}
\renewcommand{\thepage}{S\arabic{page}}
\maketitlesupplementary
\appendix
\setcounter{figure}{0}\setcounter{table}{0}
\renewcommand{\thefigure}{S\arabic{figure}}\renewcommand{\thetable}{S\arabic{table}}
\crefname{appendix}{Sec.}{Secs.}\Crefname{appendix}{Section}{Sections}
\crefname{subappendix}{Sec.}{Secs.}\Crefname{subappendix}{Section}{Sections}
\crefname{section}{Sec.}{Secs.}\Crefname{section}{Section}{Sections}
\crefname{subsection}{Sec.}{Secs.}\Crefname{subsection}{Section}{Sections}

\section{Implementation Details}
\label{sec:supp-implementation}
\paragraph{Multiview encoder.}
We resize each scene image to $224\times224$ and fuse features from the frozen DA3 Giant~\cite{DepthAnything3} and SAM~\cite{SAM3} image encoders on a $16\times16$ grid per view. We encode each click with the frozen SAM point-prompt encoder and append eight learned output tokens to the output tokens of SAM. Within the multiview encoder, the pretrained SAM two-layer two-way transformer (width 256) lets the prompt and output tokens exchange information with spatial features from all views. Four further attention layers (width 768) update both sets of features. We project the updated spatial features to obtain the instance tokens $T$. To form the target summary $h$, we average the eight learned tokens' updated features, take the mean of that vector and the first updated mask-token feature, and project the result to width 768.

\paragraph{Matching and layout decoders.}
For each candidate, a frozen DINOv3 ViT-S/16~\cite{DINOv3} encodes three textured or white-mesh canonical renders. We incorporate their viewing directions and use attention pooling to retain 16 reference tokens per view. We prepend one match token to the 48 reference tokens and add $h$ to all 49 tokens. The matcher has 12 layers at width 768. Each layer applies self-attention within the candidate, cross-attention to $T$, and a feed-forward block. The instance tokens stay fixed during matching. The layout decoder also has 12 layers at width 768. It takes ten learned layout queries and up to 192 geometry tokens and predicts three translation coordinates, a softplus-parameterized scale, and a six-dimensional rotation representation. The orientation corrector and ranker each use two layers at width 256 and eight attention heads.

\paragraph{Canonical Layout Renders.}
We center each asset at the bounding-box center of its full geometry and normalize its longest side to one. Thus, $\hat s$ in $\hat{\mathbf x}=\hat s\hat R\mathbf x+\hat{\mathbf t}$ gives the physical length of that side in meters. For a source-frame point $\mathbf y$, bounding-box center $\mathbf c_k$, and longest side $d_k$, normalization and the corresponding source-mesh transform satisfy
\begin{equation}
\begin{aligned}
\mathbf x&=(\mathbf y-\mathbf c_k)/d_k,\\
\hat{\mathbf x}&=\frac{\hat s}{d_k}\hat R(\mathbf y-\mathbf c_k)+\hat{\mathbf t}.
\end{aligned}
\label{eq:source-frame-conversion}
\end{equation}
This conversion accounts for source origins such as the bottom-center origin used in scene construction.

Each normalized asset is rendered at $256\times256$ from three viewpoints spaced $120^\circ$ apart around its canonical vertical axis. The cameras have azimuths $20^\circ$, $140^\circ$, and $260^\circ$, all at elevation $30^\circ$, and use orthographic projection with a fixed framing window. Each view has nine channels: RGB, canonical XYZ at the pixel-center ray intersection, and the unit camera-to-surface direction broadcast over the image. Background pixels are zero. We divide each render into $32\times32$ patches, yielding 64 tokens per view, and encode them with three ViT layers of width 768. Background-only patches are masked.

\paragraph{Training Data and Sampling.}
We initialize the encoders from pretrained weights and begin with six synthetic sources listed in the training corpus. These are ALBUM-Train, InternScenes~\cite{InternScenes}, WorldSimReady~\cite{WorldSimReady}, SceneSmith~\cite{SceneSmith}, ProcTHOR~\cite{ProcTHOR}, and RoboCasa~\cite{robocasa365} (\tabref{tab:training-corpus}). At update 120,000, we add the Scan2CAD~\cite{Scan2CAD} training split and its white-mesh CAD references to adapt matching to untextured assets. We continue joint training to update 150,000, sampling without replacement within each epoch.

Each synthetic sample uses 4--16 distinct covisible RGB views and 1--8 queried objects, with supporting views randomized subject to target visibility. Each real-data query contains one object and four distinct views sampled from a prepared pool of 4 to 12 observations. Layout targets are expressed in the camera frame of the first sampled image $I_0$. Each target receives one click drawn uniformly from its mask in the selected query view, so a synthetic sample contains 1--8 instance-specific clicks processed in the same forward pass. The one-view and four-view tests change the input observations while keeping network weights fixed.

\paragraph{Reference Bank.}
Training uses 20 candidates shared by the targets of a sample, always including their source assets. The ALBUM-Train sampler draws half of its negatives from precomputed hard neighbors. Synthetic sources use RGB-textured asset references. Scan2CAD~\cite{Scan2CAD} contributes white-mesh CAD references from update 120,000 onward. Each candidate uses a consistent appearance across its three matching views and canonical layout renders. ALBUM evaluation uses textured references and fixed 200-candidate pools; Scan2CAD uses its untextured CAD references and scan-specific inventories. During training, layout reads the ground-truth asset; during validation and inference, it reads the predicted asset. Classification logits are computed independently of the layout asset selection.

\paragraph{Optimization.}
We train feature fusion and the multiview encoder, reference pooling, both cross-attention decoders, and layout prediction, including the three-layer canonical-render ViT. The geometry backbone and its camera modules, the SAM~\cite{SAM3} image and prompt encoders, and the reference-image backbone stay frozen. The schedule spans 150,000 training updates, with 3,600 warmup updates, AdamW, weight decay 0.05, and cosine decay. Peak learning rates are $10^{-4}$ for the pretrained mask decoder and $3\times10^{-4}$ for the remaining trainable heads. Training uses eight RTX 4090 GPUs, six samples per GPU, BF16 mixed precision, and no gradient accumulation.

\section{Auxiliary Multi-View Mask Prediction}
\label{sec:supp-mask}
\paragraph{Mask readout.}
The multiview encoder predicts the same prompted object's mask in every input view using the mask readout of SAM~\cite{SAM3}. Learned residual projections map the encoder outputs back to the native SAM token and spatial features at width 256. The SAM upsampling module then expands the spatial features from $16\times16$ to $64\times64$ per view. Let $U_{ji}(u)$ denote the upsampled feature at pixel $u$ in view $i$ for target $j$, and let $z_j^{\mathrm{mask}}$ be its updated mask-token feature. SAM's mask hypernetwork MLP maps the mask token to channel weights shared across views:
\begin{equation}
\begin{aligned}
w_j^{\mathrm{mask}}&=\operatorname{MLP}_{\mathrm{mask}}(z_j^{\mathrm{mask}}),\\
b_{ji}(u)&=(w_j^{\mathrm{mask}})^\top U_{ji}(u).
\end{aligned}
\label{eq:supp-mask-readout}
\end{equation}
Here, $b_{ji}$ denotes foreground logits and $\sigma(b_{ji})$ the corresponding probabilities. Sharing the mask token links predictions for the same target across views.

\paragraph{Supervision.}
Ground-truth masks identify the same object instance across views. We resize them to the prediction resolution by adaptive average pooling, preserving fractional foreground coverage. For each target, we flatten all views into a logit vector $b_j$ and a target vector $y_j$, and write $p_j^{\mathrm{mask}}=\sigma(b_j)$. The auxiliary objective combines pixel-averaged binary cross-entropy with a soft Dice loss:
\begin{equation}
\begin{aligned}
\ell_j^{\mathrm{Dice}}&=1-\frac{2\langle p_j^{\mathrm{mask}},y_j\rangle+1}
{\|p_j^{\mathrm{mask}}\|_1+\|y_j\|_1+1},\\
\mathcal L_{\mathrm{mask}}&=\frac{1}{J}\sum_j\left[
\operatorname{BCE}(b_j,y_j)+\ell_j^{\mathrm{Dice}}\right].
\end{aligned}
\label{eq:supp-mask-loss}
\end{equation}
For each target, we compute Dice over its views jointly. We average both loss terms over targets and weight the mask objective by $\lambda_{\mathrm{mask}}=0.2$ to supervise cross-view target association.

\begin{figure*}[p]
\centering
\includegraphics[width=\textwidth,height=0.86\textheight,keepaspectratio]{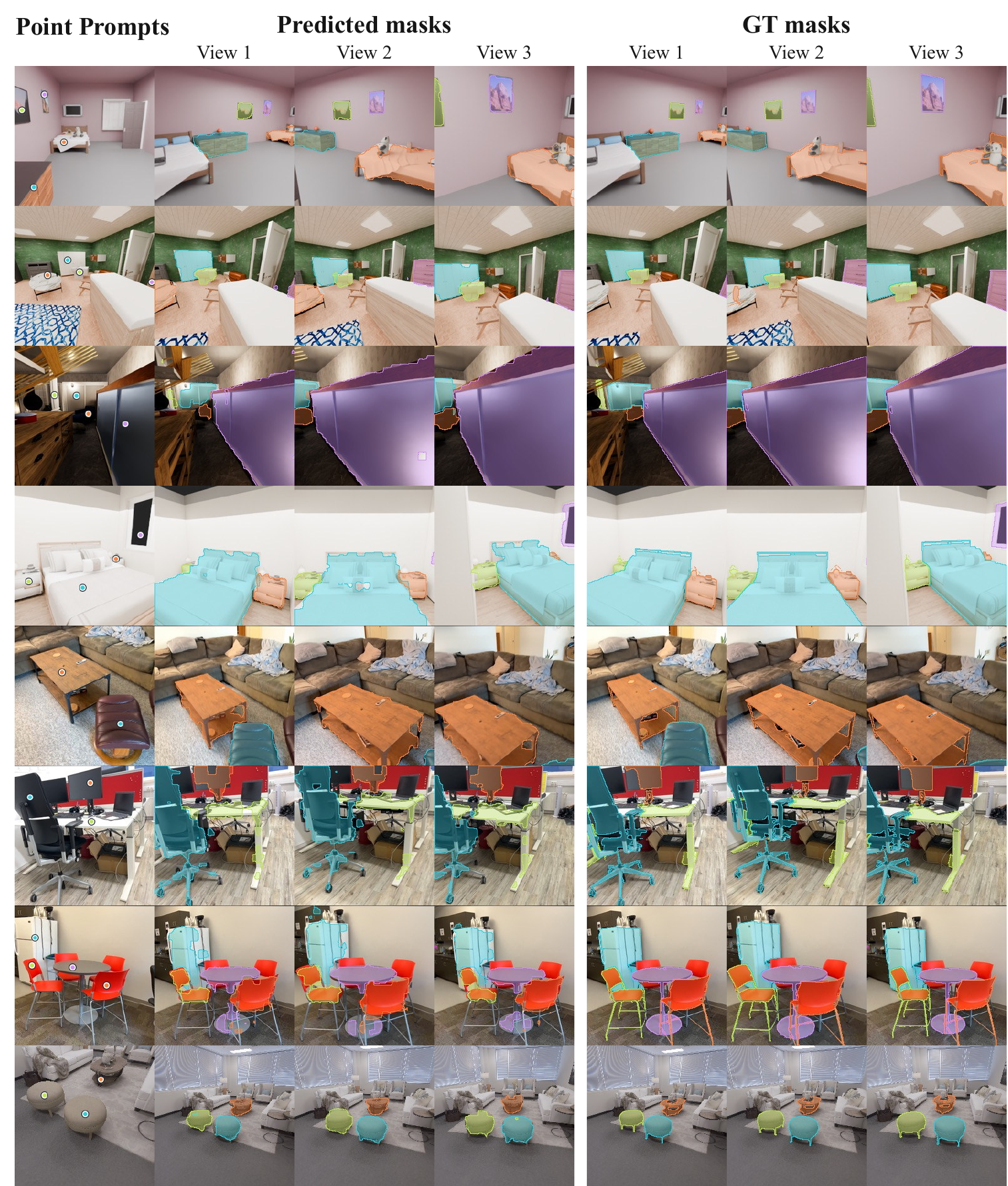}
\caption{\textbf{Multi-view instance masks.} From left to right, each row shows the point prompts, the predicted masks in views 1--3, and the corresponding ground-truth masks. Colors identify the queried instances within each scene. Examples are drawn from ALBUM-Bench, ScanNet++~\cite{ScanNetPP}, and Replica~\cite{Replica}.}
\label{fig:supp-mvmask}
\end{figure*}

\paragraph{Qualitative mask predictions.}
We visualize the multi-view masks predicted by our model in \cref{fig:supp-mvmask}. Given a single click per target in the first view, the model segments the same object instance in the other views, indicating that the shared instance tokens capture instance-specific appearance across viewpoints. The predicted masks differ from the ground truth in some regions. Mask prediction provides auxiliary supervision for our primary tasks of asset retrieval and layout estimation.

\section{Orientation Hypotheses and Layout Supervision}
\label{sec:supp-orientation}
\label{sec:supp-loss}
\paragraph{Orientation hypotheses.}
To resolve ambiguous headings, we generate $H=12$ evenly spaced yaw offsets about the asset's canonical vertical axis, starting from the predicted 3D rotation $R_j^0$. All hypotheses share the predicted translation and scale. For each hypothesis $h$, the model predicts an axis-angle correction $\delta_{jh}$ bounded to less than $20^\circ$ and scores the corrected rotation with ranker logit $\beta_{jh}$:
\begin{equation}
\begin{aligned}
R_{jh}^{\mathrm{init}}&=R_j^0R_z(2\pi h/H),\\
\widetilde R_{jh}&=\exp([\delta_{jh}]_\times)R_{jh}^{\mathrm{init}},\\
\hat R_j&=\widetilde R_{j\hat h_j},\qquad
\hat h_j=\arg\max_h \beta_{jh}.
\end{aligned}
\label{eq:pose-proposals}
\end{equation}
The corrector and ranker use the instance tokens $T$ and the selected asset's geometry tokens. The ranker also receives the corrected rotation embedding and the mean layout query.

\paragraph{Layout supervision.}
For target $j$, let $(\mathbf t_j^\star,s_j^\star,R_j^\star)$ denote its ground-truth layout in the first camera frame. The translation and scale losses are
\begin{equation}
\begin{aligned}
\ell_{t,j}&=\frac{1}{3}\sum_{d=1}^{3}\rho_{0.25}(\hat t_{jd}-t_{jd}^\star),\\
\ell_{s,j}&=|\log\bar s_j-\log\bar s_j^\star|
+\max(0,s_{\min}-\hat s_j).
\end{aligned}
\label{eq:translation-scale-loss}
\end{equation}
where $\rho_{0.25}$ is smooth-$\ell_1$ with transition $0.25$, $\bar s_j=\max(\hat s_j,10^{-6})$, $\bar s_j^\star=\operatorname{clip}(s_j^\star,10^{-2},10^2)$, and $s_{\min}=10^{-3}$.

We measure rotation error on 256 canonical mesh points $X_j$, accounting for the asset's discrete symmetry group $\mathcal G_j$:
\begin{equation}
e_j(R)=\min_{S\in\mathcal G_j}\frac{1}{3|X_j|}
\sum_{\mathbf x\in X_j}\left\|(R_j^\star)^\top R\mathbf x-S\mathbf x\right\|_1,
\label{eq:symmetry-error}
\end{equation}
For asymmetric assets, $\mathcal G_j$ contains only the identity. For continuously axisymmetric assets, we remove the twist about the symmetry axis. The rotation loss combines the base error, the lowest corrected error, and the correction and ranking losses:
\begin{equation}
\begin{aligned}
\ell_{R,j}={}&0.5\,e_j(R_j^0)+2\min_h e_j(\widetilde R_{jh})\\
&+\ell_{\mathrm{corr},j}+0.05\,\ell_{\mathrm{set},j}.
\end{aligned}
\end{equation}
We average $\ell_{t,j}+\ell_{s,j}+\ell_{R,j}$ over targets to obtain $\mathcal L_{\mathrm{layout}}$. For the correction loss $\ell_{\mathrm{corr},j}$, we minimize the mean corrected error of the two hypotheses with the lowest initial errors. For symmetric assets, we also include hypotheses within $0.005$ of the initial minimum. For the ranking loss $\ell_{\mathrm{set},j}$, we minimize the negative log of the total softmax probability assigned to hypotheses within $0.001$ of the best corrected error.

\section{Data Construction Details}
\label{sec:supp-data-details}
\paragraph{Asset curation.}
We collect indoor assets from our own collections, Artiverse~\cite{Artiverse}, and InternScenes~\cite{InternScenes}. Automated checks and selected manual review remove duplicates, defective geometry, and implausible dimensions. Qwen3-VL-8B~\cite{Qwen3VL} provides semantic labels and front-direction alignment. Each asset retains its geometry and materials and receives an ID, physical dimensions, layout roles, and compatible supports.

\paragraph{Assets and canonical frames.}
The library contains 2,865 Artiverse~\cite{Artiverse}, 2,289 self-curated, and 1,807 InternScenes~\cite{InternScenes} assets across 97 fine categories, including 2,725 articulated and 4,236 static assets. For scene construction, we express assets in metric units with a vertical $+Z$ axis and a bottom-center origin. Directional assets face $-Y$. Scene layout generation applies positive uniform scaling within asset-specific physical size bounds. Articulated assets retain their part and joint metadata, while layout targets describe the whole object in its stored configuration.

\paragraph{Room appearance and layout.}
ASE~\cite{AriaSyntheticEnvironments} supplies the base wall-and-door layouts and camera trajectories. We form room polygons from wall segments and triangulate them to create floors and ceilings. We cut openings in the walls before installing doors and windows. Lighting combines HDRI illumination with ceiling fixtures and warm local lights associated with placed lamps. Layout generation seeds support furniture before adding other floor objects, wall attachments, and supported clutter. Candidate poses are checked using oriented bounding boxes, room polygons, support relations, and opening exclusion regions. Floor-standing furniture occupies at most 60\% of the floor area.

\paragraph{Appearance variation.}
We vary procedural and PBR room-surface materials while preserving the assets' authored materials. Room context guides asset selection, and layout roles determine how objects are arranged.

\paragraph{Rendering.}
We render furnished scenes along camera trajectories from ASE~\cite{AriaSyntheticEnvironments} with Blender Cycles. Persistent instance IDs link objects across views and to source assets, yielding aligned RGB observations, instance masks, depth, camera parameters, and object layouts.

\paragraph{Asset occurrence balancing.}
We distribute each asset across scenes according to a target occurrence count. During scene construction, we prioritize assets furthest below their target as a fraction of that count. A final pass adds underrepresented assets where the geometric constraints allow.

\paragraph{Training corpus and reference catalogs.}
\tabref{tab:training-corpus} summarizes the training corpus and reference catalogs. All 100,414 constructed layouts are used for training; the ALBUM-Bench scenes are additional and are not counted in this total. All variants of a base scene stay in the same split. Synthetic entries count scenes, while real-data entries count annotated object queries. The reference catalogs contain 91,373 source-specific identities, including reserved evaluation assets; this total describes catalog coverage, not the number of distinct training assets. Reserved assets are excluded from training candidate and target selection.

\begin{table*}[t]
\centering
\caption{\textbf{Training corpus and reference catalogs.} All 100,414 ALBUM-Train layouts are used for training; ALBUM-Bench scenes are additional. Other rows count eligible scenes or object queries. Scan2CAD~\cite{Scan2CAD} is introduced at update 120,000 of 150,000. Reference counts include reserved unseen identities and are not deduplicated across sources; reserved identities are excluded from training targets and candidate sets.}
\label{tab:training-corpus}
\small
\setlength{\tabcolsep}{8pt}
\begin{tabular}{@{}cccc@{}}
\toprule
Source & Sampling unit & Corpus items & Prepared reference identities \\
\midrule
ALBUM-Train (ours) & Layout & 100,414 & 6,961 \\
InternScenes~\cite{InternScenes} & Scene & 8,061 & 15,484 \\
WorldSimReady~\cite{WorldSimReady} & Scene & 3,499 & 19,206 \\
SceneSmith~\cite{SceneSmith} & Scene & 1,305 & 41,531 \\
ProcTHOR~\cite{ProcTHOR} & Scene & 37,897 & 1,573 \\
RoboCasa~\cite{robocasa365} & Scene & 5,020 & 3,569 \\
\midrule
Synthetic subtotal & Scene/layout & 156,196 & 88,324 \\
Scan2CAD~\cite{Scan2CAD} train & Object query & 11,041 & 3,049 \\
\midrule
Total & Mixed units as above & 167,237 & 91,373 \\
\bottomrule
\end{tabular}
\end{table*}

\begin{table*}[t]
\centering
\caption{\textbf{Full-benchmark retrieval with one and four views.} Top-1 and Top-5 report exact-asset accuracy (\%) over identical 200-candidate pools. Class averages weight the seven groups equally; instance averages weight all 1,600 targets equally. Our one- and four-view results use the same checkpoint. Shading marks \colorbox{bestresult}{best} and \colorbox{secondresult}{second-best} results within each setting.}
\label{tab:private-retrieval-top5}
\scriptsize
\setlength{\tabcolsep}{3pt}
\resizebox{0.80\textwidth}{!}{%
\begin{tabular}{@{}c*{10}{c}@{}}
\toprule
Method & \multicolumn{7}{c}{Per-category Top-5 (\%) $\uparrow$} & Class avg. & \multicolumn{2}{c}{Instance avg.} \\
\cmidrule(lr){2-8}\cmidrule(lr){9-9}\cmidrule(l){10-11}
 & Cabinet & Chair & Table & Bed & Wall art & Doors & Other & Top-5 $\uparrow$ & Top-1 $\uparrow$ & Top-5 $\uparrow$ \\
\midrule
Targets & 290 & 164 & 138 & 65 & 96 & 85 & 762 & \textemdash & 1,600 & 1,600 \\
\midrule
\multicolumn{11}{c}{\textit{1-view observations}} \\
CNOS~\cite{CNOS} & 47.24 & \secondscore{81.10} & \secondscore{72.46} & \secondscore{73.85} & \secondscore{79.17} & \secondscore{81.18} & \secondscore{66.80} & \secondscore{71.68} & \secondscore{44.69} & \secondscore{67.00} \\
OpenShape~\cite{OpenShape} & \secondscore{48.62} & 68.90 & 68.12 & 63.08 & 76.04 & 75.29 & 66.54 & 66.66 & 39.88 & 64.56 \\
Uni3D~\cite{Uni3D} & 23.10 & 60.98 & 46.38 & 40.00 & 22.92 & 31.76 & 45.54 & 38.67 & 19.13 & 40.81 \\
ROCA~\cite{ROCA} & 12.07 & 43.29 & 39.13 & 1.54 & 0.00 & 0.00 & 5.77 & 14.54 & 3.69 & 12.81 \\
\cmidrule(lr){1-11}
Ours & \bestscore{83.10} & \bestscore{91.46} & \bestscore{86.23} & \bestscore{87.69} & \bestscore{93.75} & \bestscore{96.47} & \bestscore{84.91} & \bestscore{89.09} & \bestscore{61.56} & \bestscore{86.63} \\
\midrule
\multicolumn{11}{c}{\textit{4-view observations}} \\
CNOS~\cite{CNOS} & \secondscore{60.69} & \secondscore{91.46} & \secondscore{82.61} & \secondscore{89.23} & \secondscore{85.42} & \secondscore{88.24} & \secondscore{74.93} & \secondscore{81.80} & \secondscore{53.81} & \secondscore{76.63} \\
OpenShape~\cite{OpenShape} & 58.28 & 81.10 & 76.81 & 84.62 & 79.17 & 87.06 & 73.49 & 77.22 & 45.94 & 73.31 \\
Uni3D~\cite{Uni3D} & 26.90 & 64.02 & 50.00 & 44.62 & 17.71 & 34.12 & 47.38 & 40.68 & 20.38 & 43.00 \\
ROCA~\cite{ROCA} & 13.79 & 45.73 & 44.20 & 6.15 & 0.00 & 0.00 & 8.01 & 16.84 & 4.13 & 15.06 \\
HOC-Search~\cite{HOCSearch} & 30.69 & 70.12 & 60.14 & 73.85 & 8.33 & 34.12 & 35.17 & 44.63 & 24.56 & 40.00 \\
\cmidrule(lr){1-11}
Ours & \bestscore{89.66} & \bestscore{98.78} & \bestscore{97.10} & \bestscore{100.00} & \bestscore{96.88} & \bestscore{98.82} & \bestscore{91.86} & \bestscore{96.16} & \bestscore{74.94} & \bestscore{93.63} \\
\bottomrule
\end{tabular}}
\end{table*}

\begin{figure*}[p]
\centering
\includegraphics[width=\textwidth,height=0.86\textheight,keepaspectratio]{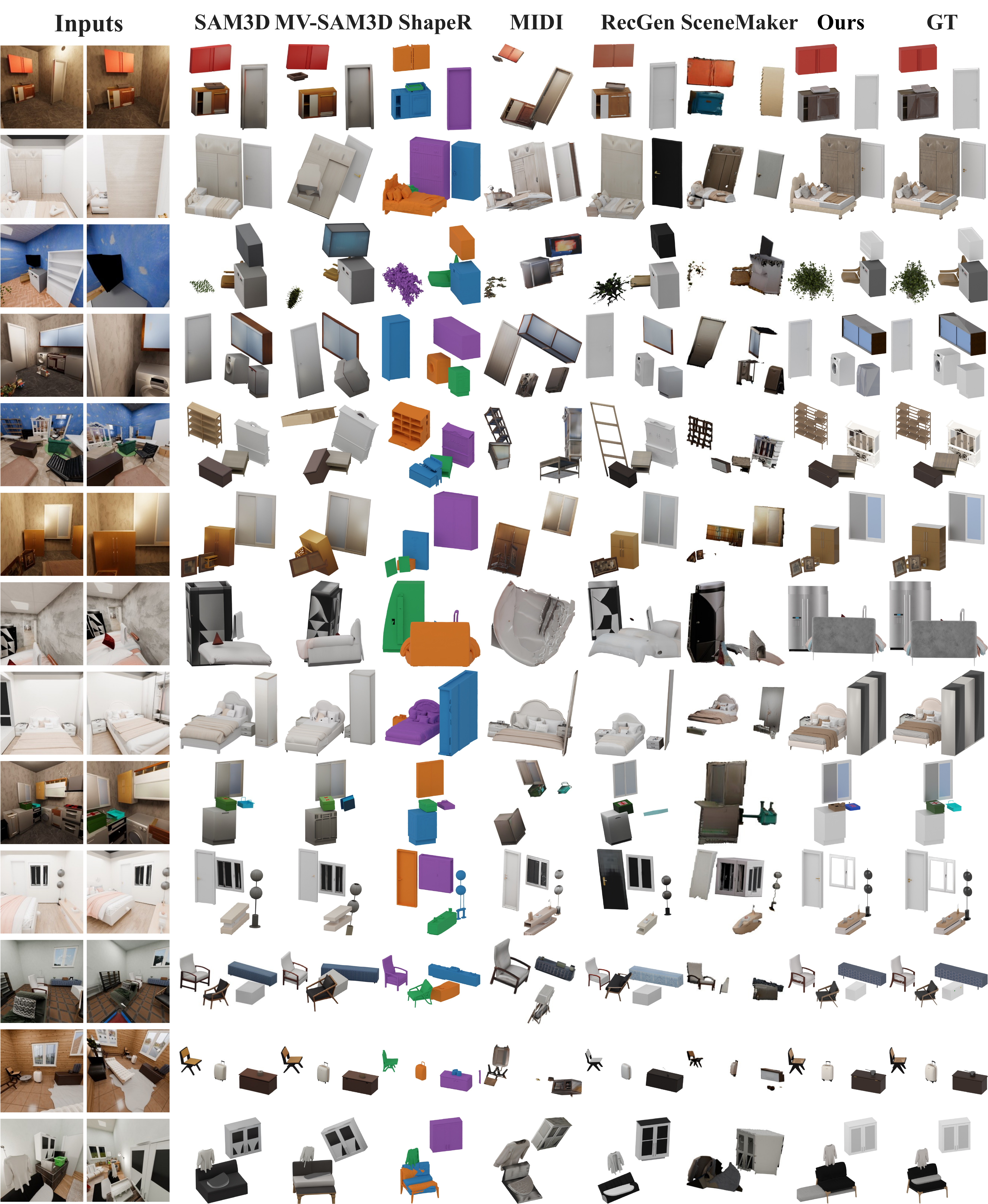}
\caption{\textbf{Additional comparisons on ALBUM-Bench.} Each row shows two input views, the reconstructions of SAM3D~\cite{SAM3D}, MV-SAM3D~\cite{MV-SAM3D}, ShapeR~\cite{ShapeR}, MIDI~\cite{MIDI}, RecGen~\cite{RecGen}, SceneMaker~\cite{SceneMaker}, and ours, and the ground truth. Our method retrieves library assets and keeps their geometry and materials.}
\label{fig:supp-ourbench}
\end{figure*}

\begin{figure*}[t]
\centering
\includegraphics[width=0.8\textwidth]{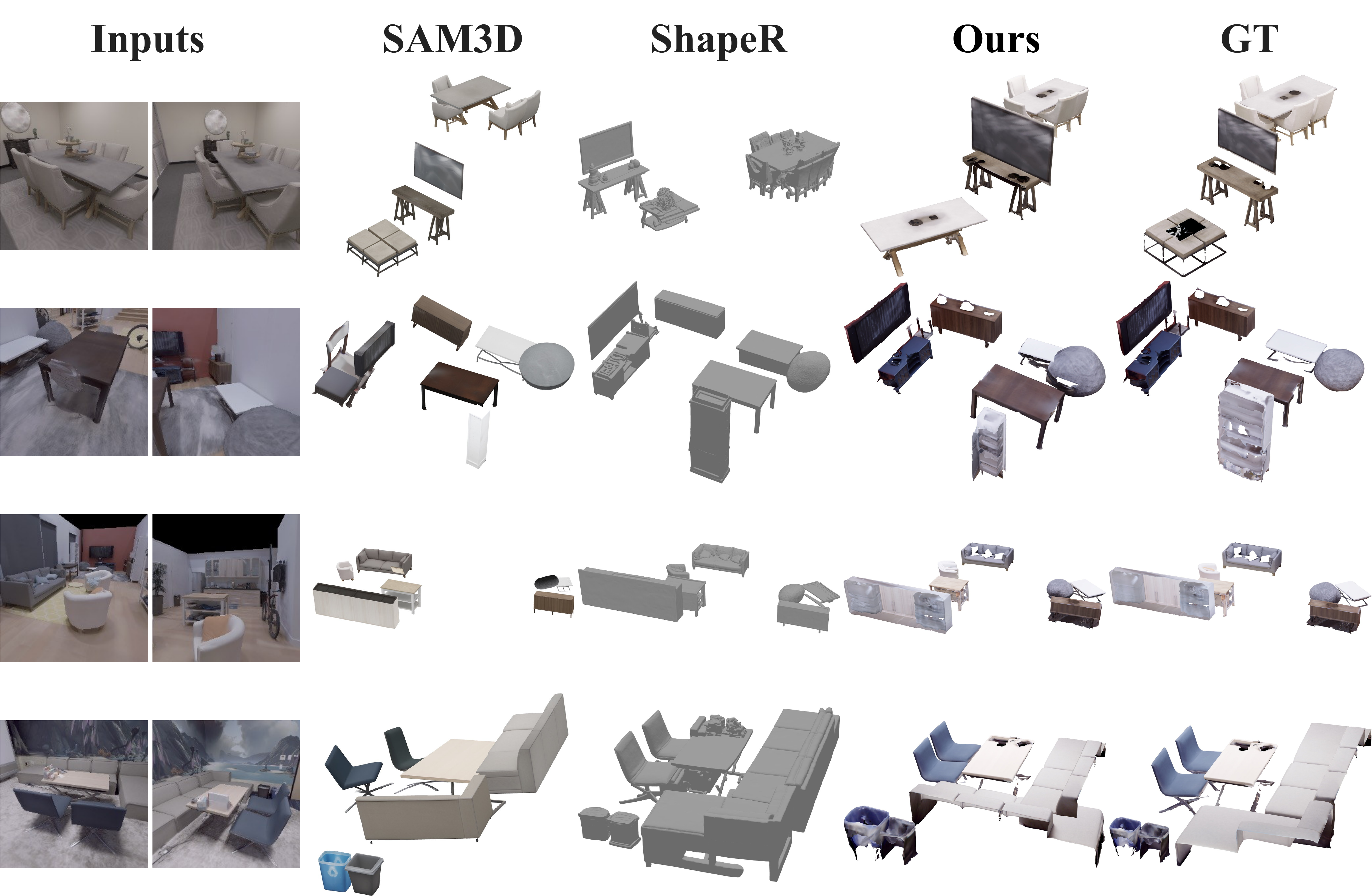}\\[2pt]
\includegraphics[width=0.9\textwidth]{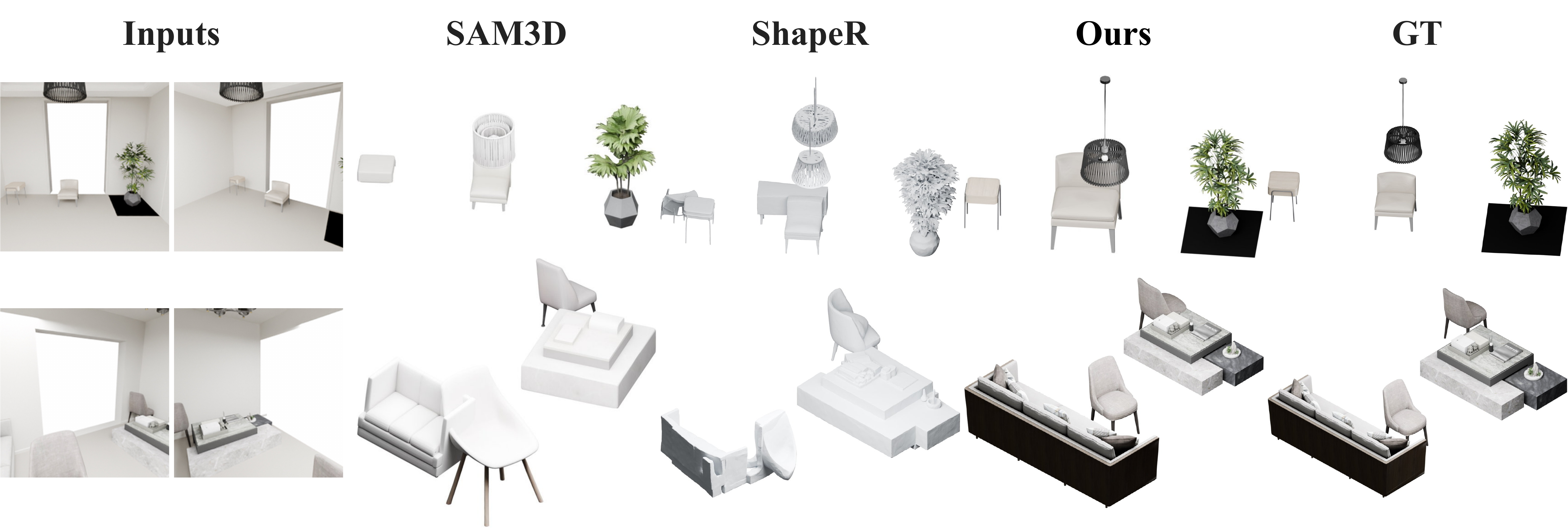}
\caption{\textbf{Additional reconstructions with unseen scenes and asset libraries.} Replica~\cite{Replica} (top, six input views) and 3D-FRONT~\cite{3D-FRONT} (bottom, four views) supply ground-truth asset libraries, with scenes and assets unseen during training.}
\label{fig:supp-unseen}
\end{figure*}

\section{Evaluation Protocols and Additional Results}
\label{sec:supp-benchmark}
\subsection{ALBUM-Bench}
\label{sec:supp-private-retrieval}

\paragraph{Retrieval metrics.}
Top-$k$ is the percentage of targets whose annotated asset appears among the first $k$ candidates. The main retrieval comparison uses 824 unseen-asset targets. \tabref{tab:private-retrieval-top5} reports results on all 1,600 targets using the same predictions and candidate pools. Class averages weight the seven category groups equally, and instance averages weight targets equally. Doors includes window and door assemblies, and Other collects the remaining labels.

\paragraph{Retrieval baselines.}
CNOS~\cite{CNOS} averages DINOv2 ViT-L/14~\cite{DINOv2} descriptors across three canonical renders and uses ground-truth masks for queries. OpenShape~\cite{OpenShape} (G14) and Uni3D~\cite{Uni3D} (B) compare masked RGB crops with embeddings of 10,000 colored surface points per candidate. We average image-based scores over visible views. ROCA~\cite{ROCA} uses ground-truth boxes, masks, and camera intrinsics, predicts the category across views, and ranks candidates by mean retrieval distance. HOC-Search~\cite{HOCSearch} initializes a gravity-aligned box from four depth views and searches the fixed candidate pool for up to 200 iterations. It ranks visited candidates only. Failed searches and missing ground-truth identities count as misses.

\subsection{Object Layout Evaluation}
\label{sec:supp-private-layout}
All six layout baselines use released weights, visible ground-truth masks, and metric DA3~\cite{DepthAnything3} geometry from their input views. MV-SAM3D~\cite{MV-SAM3D} fuses four views. SAM3D~\cite{SAM3D}, MIDI~\cite{MIDI}, Mira-Scene~\cite{MiraScene}, FoundationPose~\cite{FoundationPose}, and MegaPose~\cite{MegaPose} use the query view. MIDI generates the four meshes jointly, and we fit one shared similarity using their box centers and the centers recovered from DA3 depth. Mira-Scene uses its native joint solver. FoundationPose and MegaPose receive the exact CAD and its physical size and use five network refinement iterations. We disable optional depth ICP for MegaPose.

We sample 20,000 points per mesh uniformly by surface area in the camera frame of $I_0$. For predicted and ground-truth point sets $P$ and $G$, with ground-truth diameter $d$, we compute the bidirectional distance
\begin{equation}
\begin{aligned}
\operatorname{ADD\text{-}S}(P,G)=\frac{1}{2d}\Bigg(&\frac{1}{|P|}\sum_{\mathbf p\in P}\min_{\mathbf g\in G}\|\mathbf p-\mathbf g\|_2\\
&+\frac{1}{|G|}\sum_{\mathbf g\in G}\min_{\mathbf p\in P}\|\mathbf g-\mathbf p\|_2\Bigg).
\end{aligned}
\end{equation}
ADD-S@0.1 counts targets with error below 0.1. AABB IoU measures overlap of the axis-aligned mesh bounds. Both use the original predicted layouts. ICP-Rot measures the corrective rotation from identity-initialized rigid ICP~\cite{BeslICP} with fixed scale and up to 2,000 iterations. For angles $e_i$ in degrees, Rot-AUC@30 is the mean of $\max(0,1-e_i/30)$. \tabref{tab:private-joint} and \tabref{tab:private-source} break down performance by asset split and scene source.

\begin{table}[t]
\centering
\caption{\textbf{Retrieval and layout accuracy by asset split.} The same checkpoint uses one or four RGB views ($V$). Seen and unseen refer to asset identities in task training. Top-1 and Top-5 report exact-asset retrieval accuracy. Top-1 and Top-5 are percentages. ADD-S@0.1 reports the fraction of targets with normalized ADD-S below 0.1, in $[0,1]$.}
\label{tab:private-joint}
\scriptsize
\setlength{\tabcolsep}{2pt}
\begin{tabular*}{\columnwidth}{@{\extracolsep{\fill}}cccccc@{}}
\toprule
$V$ & Assets & Targets & Top-1 $\uparrow$ & Top-5 $\uparrow$ & ADD-S@0.1 $\uparrow$ \\
\midrule
1 & All & 1,600 & 61.56 & 86.63 & 0.6063 \\
1 & Seen & 776 & 63.14 & 86.21 & 0.5541 \\
1 & Unseen & 824 & 60.07 & 87.01 & 0.6553 \\
\midrule
4 & All & 1,600 & 74.94 & 93.63 & 0.7688 \\
4 & Seen & 776 & 77.84 & 93.81 & 0.7178 \\
4 & Unseen & 824 & 72.21 & 93.45 & 0.8167 \\
\bottomrule
\end{tabular*}
\end{table}

\begin{table}[t]
\centering
\caption{\textbf{Four-view performance by benchmark source.} Each source contributes 320 targets evaluated with the same checkpoint and 200 candidates per scene. Top-1 and Top-5 are percentages; ADD-S@0.1 is reported in $[0,1]$.}
\label{tab:private-source}
\scriptsize
\setlength{\tabcolsep}{2pt}
\begin{tabular*}{\columnwidth}{@{\extracolsep{\fill}}ccccc@{}}
\toprule
Source & Targets & Top-1 $\uparrow$ & Top-5 $\uparrow$ & ADD-S@0.1 $\uparrow$ \\
\midrule
Ours (from ASE~\cite{AriaSyntheticEnvironments}) & 320 & 78.44 & 92.50 & 0.6313 \\
InternScenes~\cite{InternScenes} & 320 & 71.56 & 88.44 & 0.6563 \\
WorldSimReady~\cite{WorldSimReady} & 320 & 50.94 & 90.00 & 0.9031 \\
SceneSmith~\cite{SceneSmith} & 320 & 83.44 & 97.50 & 0.8156 \\
ProcTHOR~\cite{ProcTHOR} & 320 & 90.31 & 99.69 & 0.8375 \\
\bottomrule
\end{tabular*}
\end{table}

\subsection{Additional Ablation of ALBUM-Train}
\label{sec:supp-no-album-train}
To test how well the model retrieves and places assets without training on our constructed scenes, we retrain the full model for 150,000 updates using only external training sources. Unlike the 30,000-update data ablations in the main paper, this experiment evaluates all 1,600 ALBUM-Bench targets, whose scenes are unseen during training. We evaluate the same checkpoint with one or four RGB views, keeping point queries and the 200 candidates per scene fixed. \tabref{tab:supp-no-album-train} compares retrieval and layout, including targets from scenes derived from ASE~\cite{AriaSyntheticEnvironments}.

\begin{table*}[t]
\centering
\makeatletter\def\@captype{figure}\makeatother
\includegraphics[width=\textwidth]{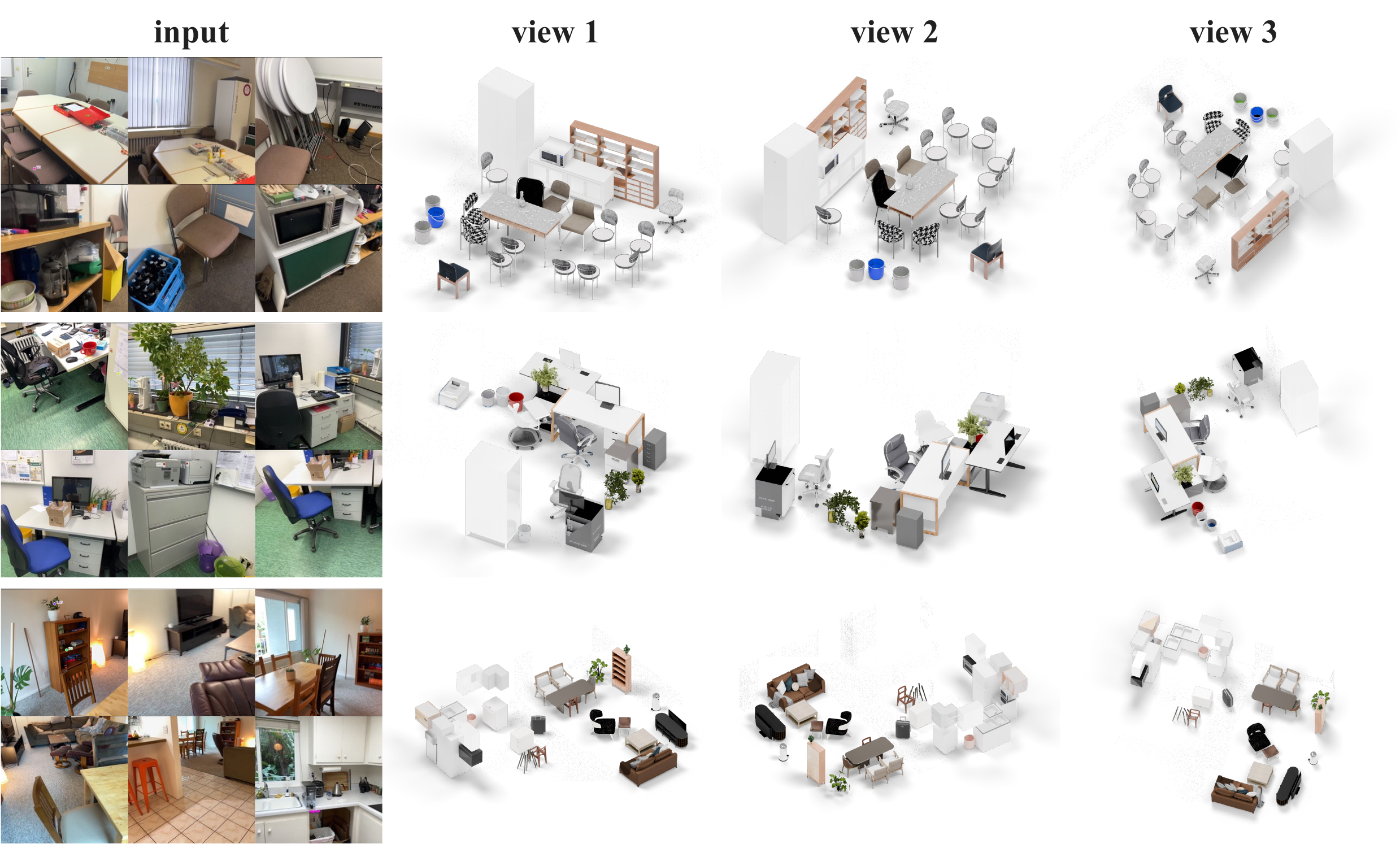}
\caption{\textbf{Reconstruction with full-library retrieval.} Each row shows selected ScanNet++~\cite{ScanNetPP} input frames and three renderings of the corresponding reconstruction. Sparse scan points show the scene context.}
\label{fig:supp-full-library}
\end{table*}

Using four views raises Top-1 from 52.06\% to 60.75\% and reduces mean ADD-S from 0.4182 to 0.3267. At four views, the model exceeds CNOS~\cite{CNOS} by 6.9 Top-1 and 9.9 Top-5 percentage points. Its ICP-Rot of $14.62^\circ$ is lower than that of every external baseline. MV-SAM3D~\cite{MV-SAM3D} achieves $16.06^\circ$ ICP-Rot and a lower mean ADD-S of 0.2497. Without ALBUM-Train, our model still outperforms the retrieval baselines. The full model (Ours-MV) achieves higher four-view Top-1 accuracy (74.94\% vs. 60.75\%) and lower mean ADD-S (0.1289 vs. 0.3267).

\begin{table}[t]
\centering
\caption{\textbf{ALBUM-Bench performance without ALBUM-Train.} All scores use the full set of 1,600 targets. The two Ours w/o ALBUM-Train rows share the 150,000-update checkpoint. $V$ is the number of input views, and Ours-MV is our full model with four views. Top-1 and Top-5 report exact-asset accuracy (\%). ICP-Rot is in degrees, and ADD-S is diameter-normalized. Dashes indicate unreported metrics.}
\label{tab:supp-no-album-train}
\scriptsize
\setlength{\tabcolsep}{2pt}
\begin{tabular*}{\columnwidth}{@{\extracolsep{\fill}}cccccc@{}}
\toprule
Method & $V$ & Top-1 $\uparrow$ & Top-5 $\uparrow$ & ICP-Rot $\downarrow$ & ADD-S $\downarrow$ \\
\midrule
OpenShape~\cite{OpenShape} & 4 & 45.94 & 73.31 & \textemdash & \textemdash \\
Uni3D~\cite{Uni3D} & 4 & 20.38 & 43.00 & \textemdash & \textemdash \\
ROCA~\cite{ROCA} & 4 & 4.13 & 15.06 & \textemdash & \textemdash \\
HOC-Search~\cite{HOCSearch} & 4 & 24.56 & 40.00 & \textemdash & \textemdash \\
CNOS~\cite{CNOS} & 4 & 53.81 & 76.63 & \textemdash & \textemdash \\
\midrule
SAM3D~\cite{SAM3D} & 1 & \textemdash & \textemdash & 16.97 & 0.2979 \\
MV-SAM3D~\cite{MV-SAM3D} & 4 & \textemdash & \textemdash & 16.06 & 0.2497 \\
MIDI~\cite{MIDI} & 1 & \textemdash & \textemdash & 47.71 & 0.4909 \\
Mira-Scene~\cite{MiraScene} & 1 & \textemdash & \textemdash & 20.84 & 0.2925 \\
FoundationPose~\cite{FoundationPose} & 1 & \textemdash & \textemdash & 26.46 & 0.2925 \\
MegaPose~\cite{MegaPose} & 1 & \textemdash & \textemdash & 36.22 & 0.5431 \\
\midrule
Ours & 1 & 61.56 & 86.63 & 14.88 & 0.2241 \\
Ours-MV & 4 & 74.94 & 93.63 & 9.74 & 0.1289 \\
\multirow{2}{*}{\textbf{Ours w/o ALBUM-Train}} & 1 & 52.06 & 80.31 & 20.15 & 0.4182 \\
 & 4 & 60.75 & 86.50 & 14.62 & 0.3267 \\
\bottomrule
\end{tabular*}
\end{table}

\subsection{Scan2CAD Retrieval and Alignment}
\label{sec:supp-scan2cad}
Following Vid2CAD~\cite{Vid2CAD}, we build each scan's candidate library from the distinct CAD assets annotated in that scan and represent each asset with three untextured renders. For evaluation, we use the known pose of the first input camera ($I_0$) to express the predicted layouts in ScanNet~\cite{ScanNet} coordinates. Results are reported in the Scan2CAD~\cite{Scan2CAD} table of the main paper.

\subsection{Core Inference Runtime}
\label{sec:supp-scene-runtime}
\begin{table}[t]
\centering
\caption{\textbf{Core inference time in seconds per scene} ($\downarrow$). Timings cover model inference with prepared inputs. Our method uses four RGB views. Dataset means weight scenes equally. Shading marks the \colorbox{bestresult}{fastest} and \colorbox{secondresult}{second-fastest} methods.}
\label{tab:scene-runtime}
\scriptsize
\setlength{\tabcolsep}{1.5pt}
\renewcommand{\arraystretch}{1.1}
\resizebox{\columnwidth}{!}{\begin{tabular}{@{}cccccccc@{}}
\toprule
Dataset & Scene & Objects & Ours & SAM3D~\cite{SAM3D} & ShapeR~\cite{ShapeR} & MIDI~\cite{MIDI} & RecGen~\cite{RecGen} \\
\midrule
Replica~\cite{Replica} & \texttt{office\_0} & 7 & \bestscore{0.381} & \secondscore{55.1} & 141.0 & 118.9 & 120.4 \\
\midrule
3D-FRONT~\cite{3D-FRONT} & Bedroom-3065 & 3 & \bestscore{0.130} & \secondscore{23.9} & 61.0 & 51.4 & 60.5 \\
\midrule
\multirow{3}{*}{ALBUM-Bench} & \texttt{sample\_0154} & 4 & \bestscore{0.206} & \secondscore{28.0} & 98.4 & 69.2 & 76.8 \\
 & \texttt{sample\_0195} & 4 & \bestscore{0.204} & \secondscore{31.4} & 79.3 & 69.2 & 60.9 \\
 & \texttt{sample\_0049} & 4 & \bestscore{0.208} & \secondscore{27.2} & 79.1 & 69.2 & 66.2 \\
\midrule
Replica & Mean (1 scene) & 7 & \bestscore{0.381} & \secondscore{55.1} & 141.0 & 118.9 & 120.4 \\
3D-FRONT & Mean (1 scene) & 3 & \bestscore{0.130} & \secondscore{23.9} & 61.0 & 51.4 & 60.5 \\
ALBUM-Bench & Mean (3 scenes) & 12 & \bestscore{0.206} & \secondscore{28.9} & 85.6 & 69.2 & 68.0 \\
\bottomrule
\end{tabular}}
\end{table}

\tabref{tab:scene-runtime} covers 22 targets across five scenes. For timing, our method uses four RGB views and point prompts, with 12 candidate assets on Replica~\cite{Replica}, four on 3D-FRONT~\cite{3D-FRONT}, and 200 on ALBUM-Bench. SAM3D~\cite{SAM3D} and MIDI~\cite{MIDI} use one RGB image and masks. ShapeR~\cite{ShapeR} and RecGen~\cite{RecGen} use four views with DA3~\cite{DepthAnything3} depth on Replica and 3D-FRONT and observed RGB-D on ALBUM-Bench. Masks are predicted on 3D-FRONT and supplied on the other datasets.

With weights preloaded on an NVIDIA RTX 4090, we time GPU model stages using CUDA events. Our timings cover scene encoding, retrieval, and layout. Generative timings cover conditioning, generation, and neural geometry decoding. Input and reference preparation, external depth estimation, mesh postprocessing, texturing, rendering, and export are excluded. After one warmup, we take the median of three repetitions per query group and sum group medians per scene.

\subsection{Library Transfer and Joint Evaluation}
\label{sec:supp-joint}
For a new library, we precompute reference features and keep model weights fixed. Each candidate is scored independently, so adding assets preserves existing raw scores but can change the winning identity. All quantitative candidate pools include the annotated asset.

On ALBUM-Bench, joint success requires both the exact asset identity and ADD-S below 0.1 on the predicted layout. With four views, 1,016 of 1,600 targets meet both criteria, including 491 of 776 seen-asset targets and 525 of 824 unseen-asset targets.
\subsection{Additional Qualitative Results}
\label{sec:supp-qualitative}
\cref{fig:supp-ourbench} extends the ALBUM-Bench comparison to additional scenes and includes MV-SAM3D~\cite{MV-SAM3D} and SceneMaker~\cite{SceneMaker}. \cref{fig:supp-unseen} shows further Replica~\cite{Replica} and 3D-FRONT~\cite{3D-FRONT} reconstructions using their ground-truth libraries with fixed weights.

\paragraph{Full-library retrieval on ScanNet++.}
We additionally test retrieval over the full library, starting with all 6,961 assets for each prompted instance.
In each round, we score groups of up to 20 candidates, keep the top five within each group, and regroup the survivors until only five candidates remain.
Grouping limits the number of candidate references processed together, and we reuse the encoded observations across rounds.
\cref{fig:supp-full-library} shows that this search retrieves plausible assets for reconstructing ScanNet++~\cite{ScanNetPP} scenes.

\end{document}